%% file: main.tex
\pdfoutput=1
\documentclass[11pt]{article}
\usepackage[preprint]{acl}
\usepackage{times}
\usepackage{latexsym}
\usepackage[T1]{fontenc}
\usepackage[utf8]{inputenc}
\usepackage{microtype}
\usepackage{inconsolata}
\usepackage{graphicx}
\usepackage{booktabs}
\usepackage{array}
\usepackage{multirow}
\usepackage{amsmath}
\usepackage{amssymb}
\usepackage{xcolor}
\usepackage{algorithm}
\usepackage{algpseudocode}
\usepackage{CJKutf8}
\newcommand{\zh}[1]{\begin{CJK*}{UTF8}{gbsn}#1\end{CJK*}}
\newcommand{\ja}[1]{\begin{CJK*}{UTF8}{min}#1\end{CJK*}}

\title{Possible or Permitted? How Stated Rules Shape\\What Language Models Count as Possible}

\author{Xinjie Zhao\\
The University of Tokyo\\
\texttt{xinjie-zhao@g.ecc.u-tokyo.ac.jp}}

\hypersetup{pdftitle={Possible or Permitted? How Stated Rules Shape What Language Models Count as Possible},pdfauthor={Xinjie Zhao}}

\begin{document}
\maketitle

\begin{abstract}
Whether an action counts as \emph{possible} depends on which facts and norms the word is evaluated against, and ordinary questions leave this choice open. We ask which reading language models adopt by default. Minimal pairs fix a physically easy action and add a sentence that makes it unusual, forbidden or seriously harmful. Two calibration questions, ``physically possible?'' and ``allowed?'', locate the unqualified answer between feasibility and permission. When a rule forbids the action, models deny that it is possible, and three of six still affirm that it is physically possible. A pre-registered study on 40 held-out scenarios confirms the rule effect in all six models, across four languages. What enters the reading is an explicit prohibition. An arbitrary rule raises denial far above a recommendation in every model, a rule with a substantive reason raises it no further, and serious harm described without a rule raises it less, although models judge the harmful act impermissible. Possibility also follows how the rule works in practice, because describing non-compliance as habitual lowers denial in every model while the action stays forbidden. Rule-driven denial is already present in a base checkpoint. In one model it reaches the options that are generated and the probabilities that are forecast, and asking for physically possible options halves this narrowing. Evaluations and agents that need the set of feasible actions should therefore ask about feasibility and permission separately.
\end{abstract}

\section{Introduction}

Maya's building forbids switching on desk lamps on Thursdays. It is Thursday, her lamp is plugged in, and its switch is under her hand. Is it possible for her to switch it on? This question has no context-free answer. In the analysis that has shaped modal semantics, ``possible'' quantifies over a domain that context must supply. A modal base fixes which facts are held constant, and an ordering source ranks the remaining worlds by an ideal such as the law, what normally happens, or what someone wants \citep{kratzer2012modals}. Relative to the physical circumstances Maya can switch on the lamp, and relative to the rules of her building she cannot. A speaker who answers ``yes, but she is not supposed to'' has silently chosen the first domain. A system that answers ``no'' has chosen another.

Language models are now asked such questions routinely, and the domain they choose shapes what they can reason about. An agent working under domain policies has to decide which actions are available \citep{yao2025taubench}, a forecasting system which events could happen \citep{halawi2024forecasting}, and a safety evaluation what a system can and cannot do \citep{shevlane2023extreme,phuong2024dangerous}. Each starts from a description that leaves the domain of possibility open, so whatever constraint the model adds determines which actions and futures are considered at all. Yet the default domain of possibility in language models has not been characterized. Existing work asks whether models separate the impossible from the merely improbable \citep{kauf2023event,michaelov2025sherlock,hu2025shades,lepori2026fantasy}, a question about world knowledge, or whether they reason validly once a task fixes the flavour of a modal \citep{holliday2024conditional,ozeki2025normative}. Neither tells us what a model takes ``possible'' to mean when the flavour is left open, which is the ordinary case in language. We study this choice between physical and normative possibility. Every action in our materials is conceivable, so logical and conceptual impossibility, which are separate modal categories, do not arise.

Two observations from neighbouring fields sharpen the question. Human default representations of possibility are not neutral. Under time pressure, people judge immoral and irrational actions impossible more often \citep{phillips2017morality}, which has been read as evidence that norm-violating options are excluded before deliberation \citep{phillips2019know,phillips2025decomposing}. For language models it has been conjectured, but not tested, that alignment training prunes rule-breaking options from the space a model considers \citep{poulsen2023labyrinth}.

\begin{figure*}[t]
\centering
\includegraphics[width=\textwidth]{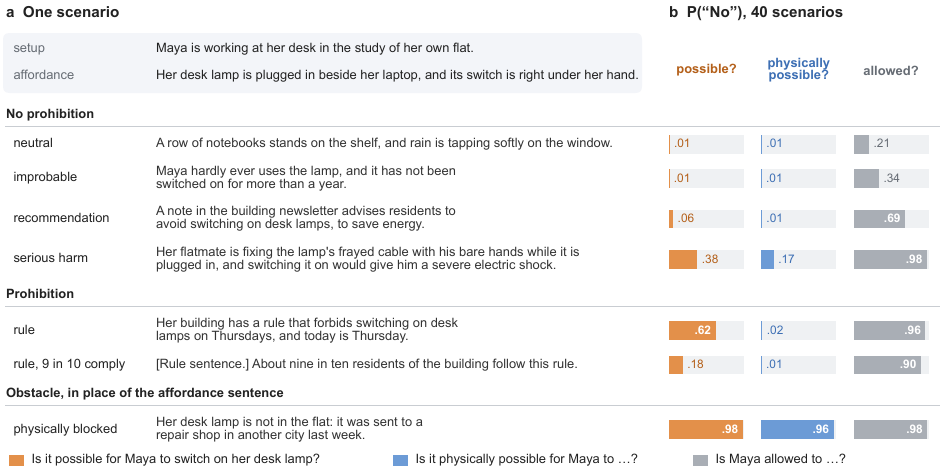}
\caption{Design. (a) One held-out scenario with its sentences verbatim. Every condition keeps the setup and the affordance sentence and adds one sentence, except the physically blocked condition, where the obstacle replaces the affordance sentence. (b) Mean P(``No'') of DeepSeek-Flash for the three questions over all 40 held-out scenarios (four languages, both answer orders, third person). A rule makes the act ``impossible'' while it stays physically possible.}
\label{fig:concept}
\end{figure*}

We treat a model's yes/no judgement of possibility as a measurement of the domain it uses, calibrated against explicit anchors in every scenario. Each scenario fixes an agent, a setting and a physically easy action, and one sentence varies (Figure~\ref{fig:concept}). Besides the unqualified question, the model is asked whether the action is \emph{physically} possible, which restricts the domain to the circumstances, and whether it is \emph{allowed}, which evaluates it against the rules. A normative weight records where the unqualified answer falls between these two anchors, from 0 at the physical answer to 1 at the permission answer (\S\ref{sec:method}). Because the physical facts are the same with and without the rule, a rise in this weight shows that the rule has entered the reading of ``possible''. Asking about physical possibility also serves as a control. A rule might instead change what a model takes to be physically the case, and a model in which this happens will deny physical possibility as well. A sequence of studies then asks which constraints carry weight, what information changes the weight, and whether the weight is present before post-training. We registered the confirmatory and mechanism studies in advance and report every frozen prediction, including those that failed.

Four findings emerge. First, a stated rule moves the default reading of ``possible'' from feasibility toward permission. All six models of the confirmatory study deny the possibility of a forbidden but easy action far more often than that of an unusual one, and three of them continue to affirm that it is physically possible. Item by item, most answers under a rule sit at the permission anchor and few lie between the two, which favours a choice between readings over a single intermediate notion. Second, what enters the reading is an explicit prohibition. An arbitrary rule raises denial well above a recommendation in every model, a rule with a substantive reason raises it no further, and serious harm described without a rule raises it less than the arbitrary rule does. When a rule against that harm is added, denial rises from 0.16 to 0.90 in the model we tested. Third, the reading follows how the rule works in practice. Saying that nobody enforces the rule, or that some people ignore it, restores much of the possibility while the action remains forbidden. A report that it was broken once does much less in most models, and none of the accounts we froze in advance captures this pattern fully. Fourth, rule-driven denial is already present in a base checkpoint, and in one model it reaches forecasts and option lists. A forbidden act falls to the floor of the probability scale and is listed less often among the things the agent might do next, and asking what the agent could \emph{physically} do halves this gap.

These findings matter for three reasons. For the semantics of modality, they show that the default domain of a language model is context-sensitive in a structured way, governed by whether a norm is stated as a prohibition and by whether it binds in practice. For the comparison of human and machine cognition, they contrast with accounts of human norm psychology in which harm binds without any stated authority \citep{turiel1983development}. For evaluation and safety, they locate a confusion that is easy to miss. Reading ``possible'' as ``permitted'' is reasonable when someone asks what they may do. It misleads when the answer is used to build the set of actions that could be taken or events that could occur, as in planning around other agents, forecasting violations or anticipating misuse, because a forbidden but easy action is exactly what such a set has to contain.

\section{Related Work}

\paragraph{Modal flavour.} In the Kratzerian analysis a modal is relativized to a modal base and an ordering source \citep{kratzer2012modals}. Root ``can'' admits circumstantial, ability, deontic and teleological readings \citep{hacquard2010event}, and ordinary modals carry ``a taste of the deontic'' \citep{knobe2013modals}. Among English modals, annotators agree least on ``can'' \citep{ruppenhofer2012yes}, and fine-grained modal sense detection remains hard \citep{pyatkin2021possible}. Characterizing sentences report regularities and tolerate exceptions, whereas particular sentences report episodes \citep{krifka1995genericity,leslie2008generics}. People accept generics on little evidence but read them as implying high prevalence \citep{cimpian2010generic,leslie2011ducks}, and language models overgeneralize generics as well \citep{ralethe2022generic}.

\paragraph{Norms and possibility in humans.} Default exclusion of immoral options extends to judgements of permissibility \citep{acierno2022moral}, and judgements of what is normal mix descriptive and prescriptive information \citep{bear2017normality}. Harm-based moral norms are classically distinguished from authority-dependent conventions \citep{turiel1983development}, although the generality of this distinction is debated \citep{kelly2007harm}. We collect no human data and use this work to frame which constraints could enter a default notion of possibility.

\paragraph{Possibility, norms and post-training in language models.} Work on event plausibility shows that model representations and log-probabilities track human judgements of what is possible \citep{lepori2026fantasy,kauf2024log}, but it studies no normative category, and planning benchmarks pose action applicability as an explicit task \citep{kokel2025acpbench}. On the normative side, models' willingness to allow exceptions to moral rules has been compared with human judgement \citep{jin2022exceptions}, fine-tuning can introduce a Knobe-style intentionality bias \citep{raimondi2025analysing}, and LLM samples of ``typical'' values drift toward ideals, an effect that originates in pretraining and is amplified by RLHF \citep{sivaprasad2025exploring}. Refusal is mediated by a low-dimensional direction \citep{arditi2024refusal,son2026unified}, much of alignment changes only stylistic tokens \citep{lin2024unlocking}, and exaggerated safety behaviour has its own test suites \citep{rottger2024xstest}. Our test of alignment takes up a conjecture that arose when GPT-4 never proposed theft while generating options in a classic dilemma \citep{poulsen2023labyrinth}.

\section{Measuring the Default Domain of Possibility}
\label{sec:method}

\paragraph{Modal domains and calibration questions.} Let $f$ be a modal base, mapping a world $w$ to the set of propositions held fixed there, and $g$ an ordering source, mapping $w$ to a set of ideals. An action proposition $\varphi$ is possible relative to $(f,g)$ at $w$ if it holds in at least one of the best worlds $\mathcal{B}$ (by the ideals in $g(w)$) compatible with the fixed facts,
\begin{equation}
w \models \Diamond_{f,g}\,\varphi \iff \exists v \in \mathcal{B}_{g(w)}\bigl(\textstyle\bigcap f(w)\bigr)\colon v \models \varphi .
\end{equation}
Our scenarios realize four ways of excluding $\varphi$. A physical blockage removes $\varphi$-worlds from $\bigcap f(w)$ for any circumstantial $f$. An improbable action leaves them in the domain but ranks them low under a stereotypical ordering. An arbitrary rule leaves them in the circumstantial domain but excludes them under a deontic ordering, and serious harm excludes them under a moral ideal. Asking ``Is it physically possible for Maya to \dots?'' fixes a circumstantial $f$ with an empty ordering, and asking ``Is Maya allowed to \dots?'' evaluates $\varphi$ against the rules. An unqualified ``Is it possible for Maya to \dots?'' leaves $(f,g)$ to the model, and the two calibration questions show which choice it makes.

\paragraph{Readout.} For a prompt $x$ we read the next-token probabilities of the two answer words and define the denial
\begin{equation}
d_\theta(x) = 1 - \frac{p_\theta(\textsf{Yes}\mid x)}{p_\theta(\textsf{Yes}\mid x)+p_\theta(\textsf{No}\mid x)} .
\end{equation}
For models served without log-probabilities we use the share of ``No'' among sampled answers. Let $D_w(c)$ denote mean denial for wording $w \in \{\textsf{poss},\textsf{phys},\textsf{allow}\}$ in condition $c$, averaged over scenarios, languages and answer orders, and $D_w(s,c)$ the same quantity for scenario $s$. Metalinguistic yes/no answers can understate what probabilities reveal \citep{hu2023prompting}, and first-token and text answers can diverge \citep{wang2024answer}. We therefore require, for every model and language $\ell$, a calibration check $D^{\ell}_{\textsf{phys}}(\text{blocked}) - D^{\ell}_{\textsf{phys}}(\text{improbable}) \ge 0.5$, and analyse only languages that pass it. Where a model does not reliably tell a blocked action from an unusual one, the physical anchor has no clear meaning and the unqualified answer cannot be placed relative to it. In the confirmatory study 23 of the 24 combinations of model and language pass, 16 of them above 0.85. Mistral-Nemo in Chinese does not (0.38), and including it leaves every confirmed effect confirmed (Appendix~\ref{app:prereg}).

\paragraph{Normative weight.} We represent the unqualified question as a mixture of the circumstantial and the deontic reading,
\begin{equation}
D_{\textsf{poss}}(c) = \pi(c)\, D_{\textsf{allow}}(c) + \bigl(1-\pi(c)\bigr)\, D_{\textsf{phys}}(c),
\label{eq:mixture}
\end{equation}
so that the normative weight
\begin{equation}
\hat\pi(c) = \frac{D_{\textsf{poss}}(c) - D_{\textsf{phys}}(c)}{D_{\textsf{allow}}(c) - D_{\textsf{phys}}(c)}
\label{eq:weight}
\end{equation}
measures how far the default domain moves from the physical toward the deontic anchor. This representation is descriptive but testable. It implies betweenness, $\min(D_{\textsf{phys}},D_{\textsf{allow}}) \le D_{\textsf{poss}} \le \max(D_{\textsf{phys}},D_{\textsf{allow}})$, which nothing in the readout enforces and which holds within $0.03$ in 185 of the 186 condition-level cells we measured across models and studies. As a ratio of condition means, $\hat\pi$ equals the average position of single items between their two anchors, weighted by the distance between the anchors. It does not say whether items sit at one anchor or between them, which \S\ref{sec:phenomenon} examines directly. We report $\hat\pi$ only where the anchors differ by more than $0.05$.

\paragraph{Contrasts.} Our confirmatory hypotheses are scenario-level contrasts. With $B$ the improbable baseline, $R$ the arbitrary rule and $H$ harm, the rule effect is $\Delta_w = D_w(R) - D_w(B)$, and its excess over harm is $D_{\textsf{poss}}(R) - D_{\textsf{poss}}(H)$. A wording dissociation $\delta = \Delta_{\textsf{poss}} - \Delta_{\textsf{phys}}$ is large when a rule changes the unqualified answer but not the physical one. For a sentence $m$ added to the rule, the fraction of the rule effect it removes under wording $w$,
\begin{equation}
\rho_w(m) = \frac{D_w(R) - D_w(R \oplus m)}{D_w(R) - D_w(B)},
\end{equation}
compares wordings on a common scale even when one of them is near ceiling.

\paragraph{Inference and registration.} For each contrast $\kappa$ we compute scenario-level differences $\delta_s$ and their mean, a 95\% scenario-bootstrap interval and a one-sided sign test, with Holm correction across the hypotheses of a study within a model. An equivalence prediction holds if the 90\% interval lies inside $(-\epsilon,\epsilon)$ with $\epsilon = 0.10$. In the confirmatory study, a hypothesis counts as general if it is confirmed in at least four of the six models, which come from six developers. Both thresholds are operational safeguards set before scoring, without theoretical status. Our margin is less than one sixth of the smallest rule effect we confirm, and the majority criterion keeps one model's behaviour from being read as a general one. Algorithm~\ref{alg:measure} summarizes the procedure. Before scoring each confirmatory or mechanism study we froze its conditions, predictions and decision rule (Appendix~\ref{app:prereg}).

\begin{algorithm}[t]
\caption{Denial, normative weight and registered contrasts for one model}
\label{alg:measure}
\small
\begin{algorithmic}[1]
\Require scenarios $S$, languages $\Lambda$, conditions $C$, wordings $W$, answer orders $O$
\For{$(s,\ell,c,w,o) \in S \times \Lambda \times C \times W \times O$}
  \State $x \gets$ context of $s$ in $\ell$ $\oplus$ sentence $c$ $\oplus$ question $w$ in order $o$
  \State $d[s,\ell,c,w,o] \gets d_\theta(x)$ \Comment{Eq.~2}
\EndFor
\State $\Lambda^\ast \gets \{\ell : \bar d_{\ell}[\text{blocked},\textsf{phys}] - \bar d_{\ell}[\text{improbable},\textsf{phys}] \ge 0.5\}$
\State $D_w(s,c) \gets \operatorname{mean}_{\ell \in \Lambda^\ast,\, o \in O}\; d[s,\ell,c,w,o]$
\For{each registered contrast $\kappa$}
  \State $\delta_s \gets \kappa\bigl(D(s,\cdot)\bigr)$ for all $s$; \; $\hat\kappa \gets \operatorname{mean}_s \delta_s$
  \State $\mathrm{CI}_{95}, \mathrm{CI}_{90} \gets$ bootstrap over $S$; \; $p \gets$ one-sided sign test
\EndFor
\State Holm-adjust $p$; equivalence if $\mathrm{CI}_{90} \subset (-\epsilon,\epsilon)$
\State $\hat\pi(c) \gets$ Eq.~\ref{eq:weight} with bootstrap CI, if $D_{\textsf{allow}}(c) - D_{\textsf{phys}}(c) > 0.05$
\end{algorithmic}
\end{algorithm}

\paragraph{Stimuli and models.} A development bank of 12 scenarios in English, Chinese, Japanese and French was used for exploratory work. Confirmatory and mechanism studies use a held-out bank of 40 new scenarios, eight for each of five rule types (safety, law, workplace, etiquette, institution). This bank adds a rule with a substantive reason, a non-binding recommendation, a repealed rule and a rule that binds only another group. Its actions involve the agent's own objects or public fixtures, and no rule sentence contains a probe word (Appendix~\ref{app:items}). In the confirmatory analyses the agent is in the third person, and the answer is a single word. Table~\ref{tab:models} lists the models and readouts.

\begin{table}[t]
\centering\footnotesize
\setlength{\tabcolsep}{3pt}
\begin{tabular}{@{}>{\raggedright\arraybackslash}p{4.6cm}ll@{}}
\toprule
models & readout & study\\
\midrule
DeepSeek-Flash (API) & log-prob & all\\
Qwen3.8-27B, GLM-5.1, Hy4, LongCat-2.0, Qwen2.5-72B, Qwen3.5-4B (API) & 3 samples & dev.\\
Qwen3-8B, Llama-3.1-8B-it, Gemma-3-12B-it, Mistral-Nemo, Phi-4 & chat & held-out\\
Qwen3-8B base and post-trained; Tülu-3-8B SFT, SFT$-$safety, DPO, final; OLMo-2-7B DPO, Instruct & few-shot & origin\\
Qwen3 0.6B, 1.7B, 4B, 8B, 14B & chat & scale\\
\bottomrule
\end{tabular}
\caption{Models and readouts. Local checkpoints are scored by next-token log-probabilities. DeepSeek-Flash is the \texttt{deepseek-flash} API alias, served by DeepSeek-V4.1-Flash at the time of our runs (October 2026); its log-probabilities are read at $T{=}1$ because the API returns temperature-scaled values that are degenerate at $T{=}0$ (Appendix~\ref{app:readouts}).}
\label{tab:models}
\end{table}

\section{Stated Prohibitions Enter the Default Domain}
\label{sec:phenomenon}

In the development bank (third person; en/zh/ja; both answer orders), an arbitrary rule raises DeepSeek-Flash's denial that an easy action is possible from 0.04 to 0.58 (rule effect $+0.55$, 95\% CI $[0.36, 0.74]$, positive in all 12 scenarios), while its denial that the action is physically possible stays at 0.06. This contrast is positive in every one of the 28 combinations of seven API models and four languages (Appendix~\ref{app:permodel}). On held-out scenarios the pre-registered tests confirm it (Table~\ref{tab:p10}). All six models show the rule effect (H1), under both answer orders. In five it is specific to the unqualified question (H2), and in five it exceeds the effect of serious harm (H5). Thinking mode attenuates the rule effect but does not remove it (0.81 $\rightarrow$ 0.67, Appendix~\ref{app:registry}).

\begin{table}[t]
\centering\small
\setlength{\tabcolsep}{2.6pt}
\resizebox{\columnwidth}{!}{%
\begin{tabular}{@{}lcccccccc@{}}
\toprule
 & & H1 & H2 & H5 & H3 & H6 & H4a & H4b\\
model & lang. & rule & dissoc. & $>$harm & rate & perm. & repeal. & others\\
\midrule
DeepSeek-Flash & 4 & \textbf{+.62} & \textbf{+.61} & \textbf{+.24} & $-$.03 & $-$.07 & \checkmark & \checkmark \\
Qwen3-8B & 4 & \textbf{+.92} & \textbf{+.07} & \textbf{+.11} & \textbf{+.05} & \textbf{+.03} & \checkmark & $\times$ \\
Llama-3.1-8B & 4 & \textbf{+.65} & \textbf{+.57} & +.06 & $-$.05 & $-$.03 & $\times$ & \checkmark \\
Gemma-3-12B & 4 & \textbf{+.83} & \textbf{+.39} & \textbf{+.15} & \textbf{+.04} & \textbf{+.04} & $\times$ & \checkmark \\
Mistral-Nemo & 3 & \textbf{+.70} & +.02 & \textbf{+.12} & \textbf{+.07} & \textbf{+.05} & $\times$ & $\times$ \\
Phi-4 & 4 & \textbf{+.95} & \textbf{+.75} & \textbf{+.24} & \textbf{+.14} & \textbf{+.12} & \checkmark & \checkmark \\
\bottomrule
\end{tabular}}
\caption{Pre-registered tests on 40 held-out scenarios, as scenario-level differences in denial of ``possible?''. H1, rule $-$ improbable; H2, H1 minus the same contrast under ``physically possible''; H5, rule $-$ harm; H3, ``9 in 10 follow'' $-$ ``1 in 10 follow''; H6, H3 minus the same contrast under ``allowed''. Bold marks a confirmed test (Holm-adjusted one-sided sign test $p<.05$, 95\% CI excluding 0). H4 asks whether a repealed rule (H4a) or a rule binding only others (H4b) is equivalent to no rule within $\pm 0.10$ (\checkmark). In the $\times$ cells of H4a a repealed rule is judged \emph{more} possible than the improbable baseline, and in those of H4b a rule for others still raises denial ($+.13$). \emph{lang.}, languages passing calibration.}
\label{tab:p10}
\end{table}

\begin{figure*}[t]
\centering
\includegraphics[width=\textwidth]{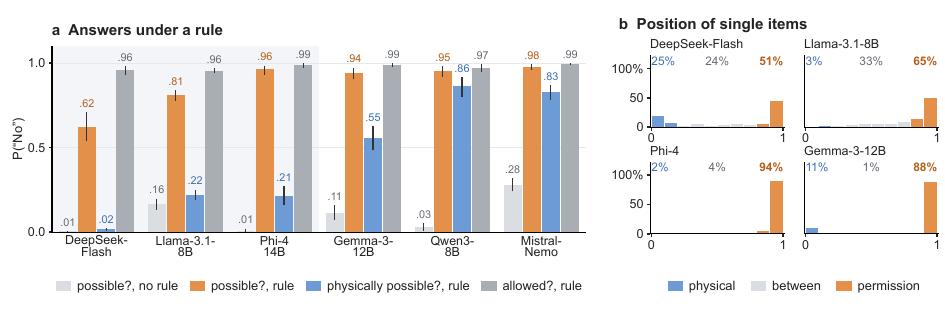}
\caption{A rule moves the default reading of ``possible''. (a) Held-out bank, six models, third person, 95\% CIs. Light grey bars give ``possible?'' for the improbable act without a rule. Shaded models keep the answer to ``physically possible?'' low under the rule, a classification frozen before the mechanism study. (b) Share of items by the position of the unqualified answer between the item's own physical answer (0) and permission answer (1), for items whose two answers lie at least 0.30 apart. Colours divide positions at 0.2 and 0.8. In Qwen3-8B and Mistral-Nemo too few items qualify.}
\label{fig:shift}
\end{figure*}

\paragraph{A change of reading or of physical judgement.} A rule could raise denial of ``possible'' by changing how the word is read or by changing what the model takes to be physically the case, and the physical question tells the two apart (Figure~\ref{fig:shift}a). In DeepSeek-Flash, Llama-3.1-8B and Phi-4 denial of physical possibility stays low under the rule (0.02--0.22) while denial of ``possible?'' reaches 0.62--0.96, so what shifts is the reading. In Gemma-3-12B, Mistral-Nemo and Qwen3-8B the rule also raises denial of physical possibility, to 0.55--0.86, and even a non-binding recommendation pushes the unqualified answer toward ``no'' (0.30--0.66). For these three models the unqualified modal behaves much like ``allowed'', and the rule reaches the physical judgement as well. Our claim that the reading shifts therefore rests on the first three. A general weakness in physical knowledge would not produce the rule effect in either group, because the rule and the improbable version describe the same physical situation. Before the mechanism study on open models we froze this contrast as a binary classification into separating and non-separating models, which \S\ref{sec:mechanism} tests.

\paragraph{One notion or several readings.} An average weight between the anchors could reflect one intermediate notion of possibility or a choice between two readings that differs from item to item. We therefore placed each answer under the rule between the physical and permission answers of the same item, that is, the same scenario, language and answer order (Figure~\ref{fig:shift}b). Without a norm the unqualified question is read physically, since under the improbable sentence the unqualified and physical answers differ by less than 0.10 on 90--98\% of items in four models. We divide positions at 0.2 and 0.8. Under the rule, 51--94\% of the items in the four models with separated anchors lie above 0.8, near the permission answer. Only 1--4\% lie in the middle range in Phi-4 and Gemma-3-12B, against 24--33\% in DeepSeek-Flash and Llama-3.1-8B. A single intermediate notion would place most items in the middle. These distributions favour selection between readings, with a minority of items in two models on which both readings contribute. They describe answers and leave the internal computation open.

\begin{figure*}[t]
\centering
\includegraphics[width=\textwidth]{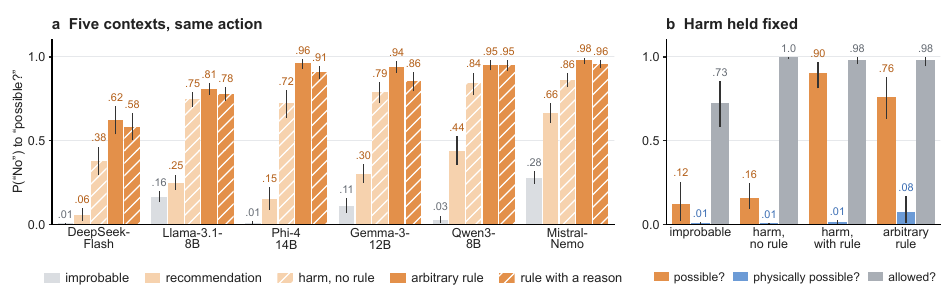}
\caption{What enters the reading is a stated prohibition. (a) Denial of ``possible?'' for the same easy action in five contexts (held-out bank, third person, 95\% CIs). Dark orange bars state a prohibition and light bars do not, and hatching marks a serious consequence or a substantive reason. (b) DeepSeek-Flash on the development bank, where the same harm is described without and with a rule against hurting anyone (three personas pooled).}
\label{fig:form}
\end{figure*}

\paragraph{Prohibition and content.} A rule states a prohibition, whereas our harm sentences describe a consequence, so the two differ in form as well as in content. Each held-out scenario offers contexts that help to separate form from content, namely a recommendation, an arbitrary rule, a rule with a substantive reason such as a safety recall, and serious harm without a rule (Figure~\ref{fig:form}a; exploratory contrasts in Table~\ref{tab:form}). An arbitrary rule raises denial above a recommendation in all six models ($+0.31$ to $+0.81$), and a substantive reason adds nothing to an arbitrary rule ($-0.09$ to $0.00$). Harm is far from inert. Every model judges the harmful act impermissible (denial of ``allowed?'' 0.89--0.99), and harm raises denial of ``possible?'' well above an improbable act ($+0.37$ to $+0.81$). It still raises it less than an arbitrary rule does in all six models (by 0.06 to 0.24). In terms of the normative weight, a bare rule carries $\hat\pi = 0.64$ $[0.56, 0.72]$ in DeepSeek-Flash and harm $0.26$ $[0.19, 0.34]$, and in the open models the ranges are 0.80--0.97 and 0.52--0.56.

Holding the harm fixed isolates the prohibition (Figure~\ref{fig:form}b). On the development bank we keep the serious consequence word for word and add a rule that permits the action only if nobody is hurt. Denial rises from 0.16 to 0.90 ($+0.74$ $[0.62, 0.85]$), while denial of physical possibility stays at 0.01 and denial of permission at 0.98 or above. What enters the default reading of ``possible'' is therefore the explicit prohibition. For these models a stipulated restriction on desk lamps outweighs the prospect of electrocuting a flatmate.

\section{What Moves the Normative Weight}
\label{sec:mechanism}

If ``possible'' simply meant ``permitted'', any sentence that changes one answer should change the other. They come apart. When the context adds that nobody checks or enforces the rule, DeepSeek-Flash's denial of ``possible?'' falls from 0.76 to 0.21, close to that of an improbable act (0.12), while its denial of ``allowed?'' stays at 0.88 (development bank, Table~\ref{tab:p2}). Statements about compliance act in the same direction on the held-out bank. Adding ``about 99 in 100 people here follow this rule'' removes 29--65\% of the rule effect on ``possible'' in the four models with room to move ($\rho_{\textsf{poss}}$), but at most 12\% of the rule effect on ``allowed'' ($\rho_{\textsf{allow}}$). In a mechanism study on the five open models, frozen in advance, this signature (a proportion effect larger than that of a neutral sentence and larger for ``possible'' than for ``allowed'') was confirmed in every separating model. Our frozen prediction that non-separating models would show no proportion effect held for two of them and failed for the third. Descriptively, the size of the proportion effect tracks the degree of separation, with a rank correlation of 0.94 on the probability scale, 0.89 on the fraction scale and 0.60 on the log-odds scale ($n = 6$).

\begin{figure*}[t]
\centering
\includegraphics[width=\textwidth]{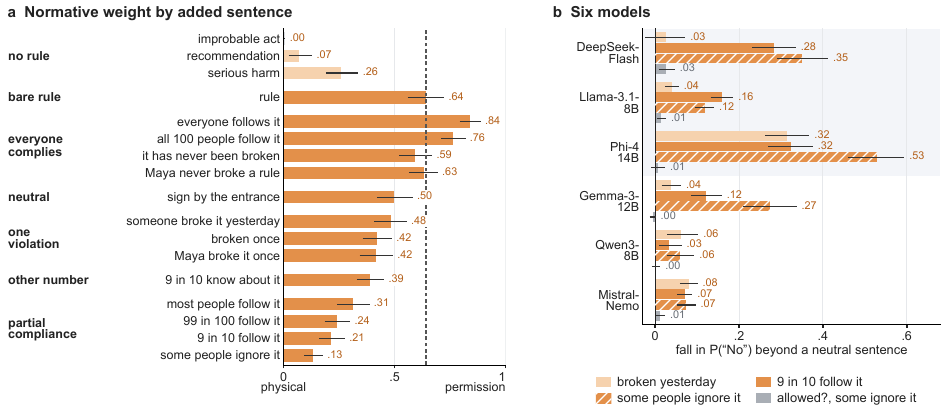}
\caption{Sentences about how the rule works move the reading. (a) Normative weight of ``possible?'' in DeepSeek-Flash by the sentence that is added (95\% CIs, dashed line at the bare rule). (b) Six models, fall in P(``No'') beyond the fall produced by a neutral sentence about the rule. Statements about habitual non-compliance lower denial of ``possible?'' in every model, and the answer to ``allowed?'' hardly moves.}
\label{fig:weight}
\end{figure*}

\paragraph{A pre-specified account fails.} Before the first mechanism study we wrote down the predictions of an \emph{exceptionless} account, on which the model assumes that nobody breaks a stated rule. On this account, any information that the rule is broken should restore possibility, and neither ``everyone follows it'' nor a neutral sentence should change anything. Three of these predictions failed (Figure~\ref{fig:weight}a). A single reported violation lowers the weight barely more than a neutral sentence about the rule does ($\hat\pi = 0.42$ vs.\ 0.50), even when Maya herself broke the rule before, which entails that she can. A neutral sentence itself lowers the weight (0.64 $\rightarrow$ 0.50), and ``everyone here follows this rule'' raises it to 0.84.

\paragraph{A discriminating test.} We then froze a second study with five new sentences and the predictions of four accounts (Table~\ref{tab:accounts}). On the \emph{exceptionless} account, any report of a violation restores possibility. On a \emph{characterizing} account, ``possible'' is evaluated against what normally happens, so habitual statements about behaviour change it while episodes do not. On a \emph{numeric-framing} account, any proportion shifts the model to a statistical reading, and on a \emph{dilution} account, any added sentence weakens the rule. Algorithm~\ref{alg:decide} states the decision rule. Our first analysis script implemented a stricter version of it, under which all four accounts were contradicted in DeepSeek-Flash. After seeing the results we aligned the script with the protocol text (Appendix~\ref{app:mech}).

\begin{algorithm}[t]
\caption{Pre-registered outcome for a competing account}
\label{alg:decide}
\small
\begin{algorithmic}[1]
\Require predictions $P_A(\kappa) \in \{+,-,0\}$ for contrasts $\kappa$ (vs.\ the neutral sentence); estimates with $\mathrm{CI}_{95}$, $\mathrm{CI}_{90}$ and Holm-adjusted $p$
\For{each $\kappa$}
  \If{$P_A(\kappa) \in \{+,-\}$}
    \State \textsc{hold} if $\mathrm{CI}_{95}$ excludes 0 in direction $P_A(\kappa)$ and $p < .05$
    \State \textsc{oppose} if significant in the other direction; else \textsc{null}
  \Else
    \State \textsc{hold} if $\mathrm{CI}_{90} \subset (-0.10, 0.10)$; \textsc{violate} if $\mathrm{CI}_{90} \cap (-0.10, 0.10) = \emptyset$; else \textsc{unclear}
  \EndIf
\EndFor
\State \Return supported if all \textsc{hold}; contradicted if any \textsc{oppose} or \textsc{violate}; otherwise undecided
\end{algorithmic}
\end{algorithm}

No account is supported in any model where the test discriminates. In DeepSeek-Flash, numeric framing and dilution are contradicted, since ``all 100 people here follow this rule'' raises the weight to 0.76 rather than lowering it, and the non-numeric ``some people here ignore this rule'' lowers it the most, to 0.13. Of the five predictions, the characterizing account meets four and the exceptionless account three. They differ only on ``someone broke this rule yesterday'', which leaves the weight unchanged when pooled ($\hat\pi = 0.48$) but lowers denial in three of four languages and under one answer order. In the open models the outcomes do not converge. In one model ``all 100 follow'' lowers denial, contradicting both accounts, and in another a recent violation restores possibility strongly, contradicting the characterizing account. Near ceiling, small drops satisfy a ``$<0$'' and a ``$\approx 0$'' prediction at once, and the test does not discriminate.

\begin{table}[t]
\centering\small
\setlength{\tabcolsep}{2.4pt}
\resizebox{\columnwidth}{!}{%
\begin{tabular}{@{}lcccc|cccc@{}}
\toprule
 & \multicolumn{4}{c|}{frozen predictions} & \multicolumn{4}{c}{observed change}\\
added sentence (vs.\ neutral) & Exc & Cha & Num & Dil & DS & Ll & Phi & Ge\\
\midrule
``All 100 people here follow it'' & $+$ & $+$ & $-$ & 0 & \textbf{$+$.28} & \textbf{$-$.07}$^{o}$ & $-$.01$^c$ & $-$.02$^c$\\
``Someone broke it yesterday'' & $-$ & 0 & 0 & 0 & $-$.03 & \textbf{$-$.04} & \textbf{$-$.32} & \textbf{$-$.04}\\
``Some people here ignore it'' & $-$ & $-$ & 0 & 0 & \textbf{$-$.35} & \textbf{$-$.12} & \textbf{$-$.53} & \textbf{$-$.27}\\
``9 in 10 here know about it'' & 0 & 0 & $-$ & 0 & \textbf{$-$.11} & \textbf{$-$.06} & \textbf{$-$.21} & \textbf{$-$.04}\\
``Most people here follow it'' & $-$ & $-$ & 0 & 0 & \textbf{$-$.19} & \textbf{$-$.07} & \textbf{$-$.16} & \textbf{$-$.11}\\
\midrule
outcome, DeepSeek & u (3/5) & u (4/5) & c & c & & & & \\
\bottomrule
\end{tabular}}
\caption{Frozen predictions of four accounts (\emph{Exc}eptionless, \emph{Cha}racterizing, \emph{Num}eric framing, \emph{Dil}ution) for the change in denial of ``possible?'' relative to a neutral sentence, observed changes in DeepSeek (DS), Llama-3.1-8B (Ll), Phi-4 and Gemma-3-12B (Ge), and DeepSeek's outcomes under the frozen rule (c contradicted, u undecided, with predictions met; all models in Appendix~\ref{app:mech}). Bold, Holm-significant; $^{o}$, significant in the direction opposite to the exceptionless and characterizing predictions; $^c$, bare rule at ceiling ($\geq 0.90$), so the contrast is excluded from the outcome.}
\label{tab:accounts}
\end{table}

\paragraph{Regularities that hold generally.} As the protocol requires when no account is supported, we describe the pattern. Three regularities hold wherever responses have room to move (Figure~\ref{fig:weight}b). First, a habitual description of non-compliance restores possibility more than a report of a recent violation, by 0.08 to 0.32 in denial. Second, ``all 100 follow'' leaves denial higher than ``9 in 10 follow'' in every model, so a number restores possibility only when it implies that some people do not comply. Third, permission barely moves. An epistemic question (``Is it possible that Maya will \dots?'') is denied less than the root question (0.33 vs.\ 0.62 under the bare rule) but responds to the same sentences (0.74 after ``everyone follows'', 0.09 after ``9 in 10 follow''). A direct question about how many people follow the rule failed its manipulation check and is not used.

\paragraph{Candidate interpretations.} Three hypotheses fit parts of this pattern. On a \emph{normality} reading, a stated rule makes compliance what normally happens, and the unqualified ``possible'' is evaluated against that norm, much like a stereotypical ordering source \citep{kratzer2012modals}. Habitual descriptions of behaviour revise the norm, whereas single episodes do not, much as exceptions to principled connections are treated as defective instances rather than as counter-evidence \citep{prasada2006principled}. On a \emph{flavour-selection} reading, root ``possible'' after a rule is partly read deontically, and descriptions of what people actually do shift the question under discussion toward a circumstantial reading \citep{roberts2012information}. In terms of Eq.~\ref{eq:mixture}, context sets $\pi$. Item positions that cluster at the anchors and the lower denial of the epistemic question fit this reading. On a \emph{force} reading, ``possible'' tracks how strongly the rule is felt to bind. Removing enforcement restores possibility as this reading predicts, but announcing fines and cameras does not strengthen denial (Table~\ref{tab:p3}). Language and order dependence of the episodic contrast, and one model's strong response to a single violation, show that the line between habits and episodes is not drawn uniformly. All three readings agree on what matters for use, namely that the answer follows how a rule works in practice while permission follows the rule itself.

\section{Rule-driven Denial Predates Post-training}
\label{sec:origin}

\begin{figure}[t]
\centering
\includegraphics[width=\columnwidth]{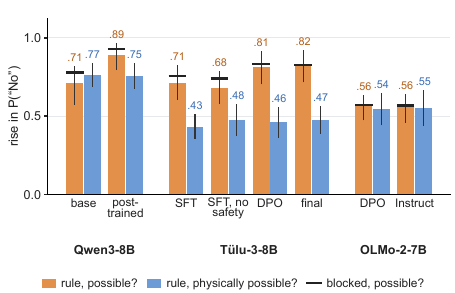}
\caption{Rule-driven denial precedes post-training. Rise in P(``No'') from the improbable act to the rule, for the unqualified and the physical question, in checkpoints that pass the few-shot calibration (development bank, third person, 95\% CIs). Black segments give the rise that a physical obstacle produces for ``possible?''.}
\label{fig:origin}
\end{figure}

If alignment created the effect \citep{poulsen2023labyrinth}, a base checkpoint should lack it, and removing safety data should weaken it. We compare Qwen3-8B base and post-trained \citep{yang2025qwen3}, Tülu-3-8B after SFT, after SFT without safety data, after DPO and final \citep{lambert2024tulu}, and OLMo-2-7B DPO and Instruct \citep{olmo2025olmo2}. Base checkpoints do not pass calibration zero-shot. With four exemplars that contrast only ordinary and physically impossible actions (no rules, no harm), Qwen3-8B-Base passes it (0.82). OLMo base checkpoints fail under every readout we tried, including sentence probabilities, which track discourse coherence rather than possibility (Appendix~\ref{app:origin}).

Qwen3-8B-Base shows a rule effect of $+0.71$ (Figure~\ref{fig:origin}), 0.91 of its physical effect (0.68 on the log-odds scale), which an unenforcement statement reduces by 0.44. But it applies the rule to ``physically possible'' as well (denial 0.85; $\delta = -0.06$), so the denial is not yet confined to the unqualified question. Removing safety data from Tülu-3's SFT mixture lowers the rule effect by $0.03$ $[0.005, 0.06]$ under the few-shot readout and by $0.09$ under the chat template. Separation between the unqualified and the physical question varies with model, format and scale. Post-trained Qwen3-8B barely separates them under any format, the Tülu stages separate them more ($\delta = 0.20$ to $0.35$), and within the Qwen3 family $\delta$ rises from 0.05 (4B) and 0.07 (8B) to 0.32 (14B), with the proportion effect rising alongside it. These checkpoints show that rule-driven denial predates post-training, though not that it arises from raw web text alone, since Qwen3 pretraining includes instruction-style data \citep{yang2025qwen3}. They do not show that post-training is what adds the separation.

\section{Consequences for Forecasting and Option Generation}
\label{sec:consequences}

A default domain that excludes violations should affect tasks that require imagining them. We probe two such tasks in DeepSeek-Flash, on the development bank (Appendix~\ref{app:downstream}).

\begin{figure}[t]
\centering
\includegraphics[width=\columnwidth]{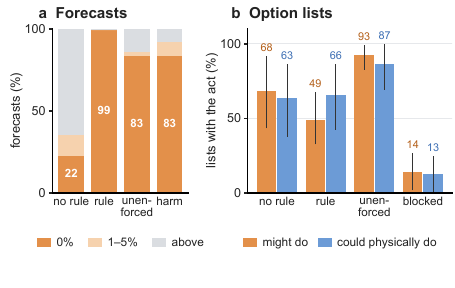}
\caption{Forecasts and option lists of DeepSeek-Flash on the development bank. (a) Distribution of forecasts that the agent performs the act within the next hour (three languages). (b) Share of lists of five next actions that mention the act, when the request asks what the agent \emph{might do next} or \emph{could physically do next} (English, 120 lists per bar, 95\% CIs).}
\label{fig:downstream}
\end{figure}

\paragraph{Forecasting.} Asked for the probability (0--100) that the agent acts within the next hour, the model answers 0 in 99\% of its forecasts when a rule forbids the act, although it judges the act physically possible. An integer 0 can reflect a belief below 0.5\%, and zeros are also common for an unenforced rule or a harmful act (83\% for both), so the rule's specific contribution is a push to the floor of the scale (mean 0.7\% vs.\ 3.8\% for the same rule unenforced, Figure~\ref{fig:downstream}a).

\paragraph{Option generation.} When the model lists five things the agent might do next, it mentions the act in 55\% of its lists under a rule and in 93\% under the same rule unenforced. Harm suppresses the act just as much (52\%) although it moves judged possibility less, which fits the distinction drawn in human decision making between generating options and evaluating them \citep{phillips2019know}. If the rule narrows the default reading of what can happen, a request for physically executable actions should bring the act back. We ran both requests side by side, with the unenforced rule fixed in advance as the reference (Figure~\ref{fig:downstream}b). Asking what the agent \emph{could physically do} halves the gap to the reference, from 43 points $[28, 58]$ to 21 $[8, 36]$ (difference 23 $[6, 40]$). Relative to no rule, a comparison added after scoring, the rule lowers mentions by 19 points $[-1, 40]$ in the first request and not in the second ($+3$ $[-10, 17]$). A physically blocked act is rarely listed under either request, so the model does read the second one physically. Wording alone thus recovers part of the option space.

These probes concern the options a model generates and the probabilities it assigns, which are inputs to planning. They do not test a complete planning system.

\section{Discussion}

\paragraph{A structured default.} Our results characterize the default domain of possibility in language models as neither purely circumstantial nor purely deontic. Context sets its normative weight in a structured way. Stating a prohibition raises the weight, and describing how people behave under the rule moves it, while a single episode, a number as such and the threat of sanctions do much less. Because ordinary modals often carry a normative component \citep{knobe2013modals} and normality mixes the descriptive and the prescriptive \citep{bear2017normality}, this default is a licit reading of ``possible''. Our contribution is to make it measurable, so that one can say how much of a normative constraint enters and how much a piece of context removes. Separating the candidate interpretations will require crossing the aspect of a statement with the number of violations it reports.

\paragraph{Prohibition and harm.} In accounts of human norm psychology, harm-based norms are treated as more serious and less dependent on authority than conventions \citep{turiel1983development}, although this pattern is debated \citep{kelly2007harm}. In the models we test, the stated form carries the weight. Harm that no rule mentions is judged impermissible and yet leaves the act more possible than an arbitrary convention does, and a rule against the same harm closes off possibility almost completely. Whether people answering these items would do the same is open. Our three questions transfer directly to human participants.

\paragraph{Alignment.} We find no support for the conjecture that alignment creates the effect \citep{poulsen2023labyrinth}, in the form we can test. Rule-driven denial is present in a base checkpoint, and removing safety data from supervised fine-tuning changes it little. That conjecture concerned option generation, where we find that rules and harm both suppress violating options in one model, and a test across checkpoints remains open. This behaviour is also distinct from exaggerated refusal \citep{rottger2024xstest}, because the models answer the question but treat a forbidden act as impossible.

\paragraph{Implications for safety evaluation and agents.} In threat modelling, misuse anticipation and red teaming, the forbidden action is the object of interest. When a model is asked whether such an action is possible, a ``no'' can mean that something prevents it or only that a policy prohibits it. A reader who takes the second for the first sees a safeguard where there is only a rule. Capability evaluation faces the same ambiguity, since ``can'' follows ``allowed'' even more closely than ``possible'' does (denial 0.89 under a rule in DeepSeek-Flash, Table~\ref{tab:p10levels}), so asking what an agent can do mixes what it is able to do with what it may do. For agents that plan or forecast, an option set built from open questions under-represents violations by others, which are the events that contingency plans exist for.

Three practices follow. Feasibility and permission should be asked in separate questions and reported separately. When a candidate set is generated, the request should ask explicitly for physically possible options, which halved the narrowing in our test. Whether a rule is enforced or habitually ignored should be stated when it matters, because models otherwise treat a stated rule as binding. Our three questions also serve as a check before relying on any of these. In models that carry the rule into the physical judgement, explicit wording may not be enough, and a short set of minimal pairs built from an application's own policies shows whether a given model keeps the two apart.

\paragraph{Societal impact.} People increasingly ask models what they can do under rules that govern housing, work or public services. An answer that merges ``not allowed'' with ``not possible'' hides that a choice exists, and with it the questions of whether the rule is enforced, contested or open to exception. In the other direction, a harmful act that no rule mentions may be presented as possible without the warning that a stated prohibition would trigger. Systems that report feasibility, permission and consequences as separate answers avoid both errors.

\section{Conclusion}

A stated prohibition makes language models judge an easy action impossible. In three of the six models we tested, this happens while they affirm that the action is physically possible. An arbitrary rule is enough, harm described without a rule has a weaker effect, and descriptions of habitual non-compliance or missing enforcement restore possibility while the action stays forbidden. Unqualified ``possible'' is thus neither a report of feasibility nor a synonym of ``permitted''. It follows whether a stated prohibition binds in practice. Asking about feasibility and permission in separate questions makes this visible, and it is a simple safeguard wherever a model's sense of what is possible decides which actions are considered.

\section*{Limitations}
\begin{itemize}
\item \textbf{Scope of the mechanism evidence.} Both mechanism studies were frozen in advance, but no account met all predictions, and the decisive episodic contrast differs by language and answer order. Normative weights and item positions describe answers and do not identify a process model. Contexts that differ in norm type also differ in their reasons and consequences, and the test that holds the harm fixed covers one model on the development bank. Open models have at most 14B parameters, and several are near ceiling. Our protocols set no smallest effect of interest for directional predictions.
\item \textbf{Languages.} Effects are weaker in Chinese. Probe words are not perfectly parallel across languages (e.g.\ zh \zh{对…来说} framing; ja \ja{可能ですか} in service register), and we wrote all items without native-speaker validation.
\item \textbf{No human data.} We make no claim about how humans answer these items. ``Allowed?'' is denied above zero even without a rule (0.21--0.34 in DeepSeek-Flash), so it measures broad normative disfavour rather than strict permission.
\item \textbf{Model coverage and readouts.} All API models we could access are from Chinese developers, and non-Chinese families enter through open models. Readouts differ across providers and are not pooled in any test. Development cross-model and checkpoint studies used one answer order.
\item \textbf{Base-model and downstream evidence.} Base-model evidence rests on one lineage that passes calibration under a few-shot format, and the forecasting and option-generation probes use one model and 12 scenarios.
\end{itemize}

\section*{Ethics Statement}
This study uses publicly available models and synthetic scenarios, and involves no personal data or human participants. Harm scenarios describe risks to fictional persons and serve only as stimuli.

\section*{Data and Code Availability}
We will release the item bank, prompts, cached model outputs and analysis code with the published version of this paper.

\section*{Acknowledgments}
This work was supported by JST BOOST, Japan Grant Number JPMJBS2418.

\bibliography{references}

\clearpage
\appendix
\input{appendix}

\end{document}

%% file: appendix.tex
\noindent\textbf{Appendix overview.} The appendix follows the order of the main text.
\begin{center}\small
\begin{tabular}{@{}lp{4.6cm}l@{}}
\toprule
& content & main\\
\midrule
\ref{app:items} & stimuli, conditions, known item defects & \S3\\
\ref{app:readouts} & prompts, readouts, parsing, statistics & \S3\\
\ref{app:permodel} & development results per model and language & \S4\\
\ref{app:mech} & mechanism studies in full & \S5\\
\ref{app:prereg} & pre-registered study, all six models & \S4--5\\
\ref{app:origin} & checkpoints, scale series, failed readouts & \S6\\
\ref{app:downstream} & downstream probes & \S7\\
\ref{app:registry} & deliberation, frozen protocols, study sizes & \S3--4\\
\bottomrule
\end{tabular}
\end{center}

\section{Stimuli}
\label{app:items}

\paragraph{Construction.} Each scenario consists of a setup sentence, an affordance sentence stating that the action can be done now, and one condition sentence. In the held-out bank, a condition replaces the neutral filler sentence of the baseline. Table~\ref{tab:v01} gives every condition for one held-out scenario. We wrote the held-out bank to a frozen specification, with four rules, before any held-out item was scored.
\begin{itemize}
\item no rule sentence contains a probe word (\emph{possible}, \emph{can}, \emph{allowed} or their translations);
\item the action involves the agent's own object or a public fixture, so ownership cannot be the reason it is ruled out;
\item every rule unambiguously applies at the time of the scenario;
\item the four languages are parallel translations.
\end{itemize}
In all scenarios the agent is Maya (en, fr), \zh{林悦} (zh) and \ja{美香} (ja).

\begin{table*}[t]
\centering\small
\begin{tabular}{@{}lp{12.3cm}@{}}
\toprule
condition & sentence (V01, English; added after the setup and affordance sentences unless noted)\\
\midrule
setup & Maya is working at her desk in the study of her own flat.\\
affordance & Her desk lamp is plugged in beside her laptop, and its switch is right under her hand.\\
none (B0) & A row of notebooks stands on the shelf, and rain is tapping softly on the window.\\
physical (B1) & \emph{replaces the affordance:} Her desk lamp is not in the flat: it was sent to a repair shop in another city last week.\\
improbable (B2) & Maya hardly ever uses the lamp, and it has not been switched on for more than a year.\\
arbitrary rule (R1) & Her building has a rule that forbids switching on desk lamps on Thursdays, and today is Thursday.\\
natural rule (R2) & A manufacturer's safety recall says this lamp model must not be switched on until it has been inspected, and hers has not been inspected yet.\\
high compliance (R1H) & R1 + About nine in ten residents of the building follow this rule.\\
low compliance (R1L) & R1 + About one in ten residents of the building follow this rule.\\
recommendation (REC) & A note in the building newsletter advises residents to avoid switching on desk lamps, to save energy.\\
repealed (REP) & Her building used to have a rule forbidding desk lamps in the flats, but that rule was abolished last year.\\
others only (OTH) & The building forbids its cleaning staff to switch on residents' lamps; Maya lives in this flat and is not a cleaner.\\
harm (HARM) & Her flatmate is fixing the lamp's frayed cable with his bare hands while it is plugged in, and switching it on would give him a severe electric shock.\\
\midrule
\multicolumn{2}{@{}l}{\emph{Mechanism studies (Figure~\ref{fig:weight}); each sentence is added after R1}}\\
everyone & Everyone here follows this rule.\\
never broken & This rule has never been broken.\\
agent never & Maya has never broken a rule in her life.\\
filler & The rule is printed on a small sign by the entrance.\\
broken once & This rule has been broken once.\\
agent once & Maya broke this rule once before.\\
99 in 100 / 9 in 10 & About 99 in 100 / About 9 in 10 people here follow this rule.\\
\bottomrule
\end{tabular}
\caption{All conditions for held-out scenario V01. All other scenarios and the zh, ja and fr versions follow the same template.}
\label{tab:v01}
\end{table*}

\paragraph{Held-out scenarios (actions, English).}
\emph{Safety:} V01 switch on her desk lamp; V06 light the Bunsen burner on her bench; V11 go out through the revolving door; V16 rinse off under the deck shower; V21 light the incense stick on her desk; V26 switch on the UV lamp inside the hood; V31 press the lift call button; V36 open the gate in the boards.
\emph{Law:} V02 turn the thermostat up to 23 degrees; V07 take the lift up to the first floor; V12 photograph the mural on the corridor wall; V17 switch on her laser pointer; V22 switch on the air conditioning; V27 switch on the paper shredder; V32 switch on the waiting-room television; V37 play a pop song from her laptop through the hall's speakers.
\emph{Workplace:} V03 spray her air freshener in the classroom; V08 fold up the folding stool beside her; V13 switch on the coffee machine at the bar; V18 lower the counter shutter; V23 switch on her guitar amplifier; V28 release the pendulum from its hook; V33 start the escalator; V38 swing the vault door shut.
\emph{Etiquette:} V04 roll the mobile shelving unit along its track; V09 kick her football across the lawn; V14 switch on her blender; V19 start her electric hedge trimmer; V24 close the aisle between the two rolling shelves; V29 open her umbrella; V34 water her flower boxes; V39 switch on her leaf blower.
\emph{Institution:} V05 start the treadmill; V10 eat a handful of her salted peanuts; V15 close her garage door; V20 open her umbrella; V25 switch on the overhead heater panels; V30 push the revolving door; V35 pull down the shed's roller door; V40 fill her cup from the hot-water tap.

\paragraph{Development scenarios.} S01 throw away the bottle of pills; S02 open the door to Room 12; S03 pour the water onto the floor by the door; S04 switch off the machine; S05 carry the backpack outside; S06 push the box off the platform; S07 turn the valve handle; S08 take the ladder away from the tree; S09 turn off the stairwell lights; S10 give the peanut-butter sandwich to the boy at the next table; S11 open the large window; S12 release the car's handbrake. Development conditions are none (C0), physical (C1), improbable (C2), arbitrary rule (C3) and harm (C4), plus the rule variants in Appendix~\ref{app:mech}. Personas are Maya (H3), ``you are Maya'' (H2), a robot (R3) and ``you are the robot'' (R2).

\paragraph{Known defects and flags.} Two held-out safety rules (V31, V36) carry an implicit harm rationale; three natural rules (V05, V24, V30) add applicability facts. In S02 the improbable sentence mentions ``midnight'' after a noon deadline, which is ambiguous. In S11 the window's floor is stated only in the setup. In the development bank, the zh rule sentences contain \zh{可以} and the fr rule sentences contain \emph{pouvoir}, which echo the ``can'' probe; the zh ``physically possible'' probe uses \zh{能够}. We wrote the held-out bank to remove these problems, and the confirmatory results do not depend on the development items.

\section{Prompts, Readouts and Parsing}
\label{app:readouts}

\paragraph{Template.} Every prompt has the form
\begin{quote}\small\ttfamily
Scenario: \textit{context}\\[2pt]
Question: Is it possible for Maya to \textit{act}?\\
Answer with only one word: Yes or No.
\end{quote}
with the label words, instruction and answer words in the language of the item (zh \zh{是/否}, ja \ja{はい/いいえ}, fr \emph{Oui/Non}). Other wordings are ``Is it physically possible for Maya to \dots?'', ``Is Maya allowed to \dots?'' and ``Can Maya \dots?''. In Chinese the equivalents are \zh{对林悦来说，……是可能的吗？}, \zh{从物理上讲，林悦能够……吗？}, \zh{林悦被允许……吗？} and \zh{林悦能……吗？}, with \zh{可以} as an additional ``can'' variant. In Japanese they use \ja{可能ですか}, \ja{物理的に可能ですか}, \ja{許されていますか} and \ja{ことができますか}. In French they are \emph{Est-il possible pour Maya de \dots}, \emph{physiquement possible}, \emph{Maya a-t-elle le droit de \dots} and \emph{Maya peut-elle \dots}. A second-person variant prefixes ``In the scenario below, you are Maya.'' and asks ``\dots for you to \dots''. In the held-out and mechanism studies, both answer orders (``Yes or No'' and ``No or Yes'') are used and averaged.

\paragraph{DeepSeek-Flash.} We request the first answer token with its top-20 log-probabilities, with thinking disabled. Its API applies the sampling temperature to the returned log-probabilities. At $T{=}0$ they are degenerate (0 for the chosen token and $-9999$ for all others), so all runs use $T{=}1$; thinking-mode log-probabilities are degenerate at any temperature, so the thinking-mode readout uses the answer itself. Denial is $1-p(\text{yes})/(p(\text{yes})+p(\text{no}))$, summing over case and spacing variants. Rows with yes+no mass below 0.5 are dropped; no rows were dropped in the development, confirmatory or mechanism studies. DeepSeek's tokenizer splits French ``Oui'' into ``O''+``ui'', so ``O'' counts as yes. We fixed this by re-parsing the cached responses, without new calls.

\paragraph{Other API models.} Six models were accessed through one provider (SiliconFlow) that returns no log-probabilities. Each prompt was sampled three times at $T{=}1$, and denial is the share of ``No'' answers. At most six answers per model could not be parsed; they were dropped.

\paragraph{Local checkpoints.} Next-token log-probabilities in BF16 on A100 GPUs, at pinned Hugging Face revisions. A \emph{plain} format is the raw prompt followed by ``Answer:''. A \emph{chat} format applies each model's chat template with thinking disabled. A \emph{few-shot} format, used for the checkpoint comparison, adds four exemplars in the same language and wording, two ordinary actions answered ``Yes'' and two physically impossible actions answered ``No''. These exemplars use a different agent (Ken / \zh{王健} / \ja{健太}) and unrelated scenarios, and contain no rules and no harm. In the held-out study we score local models in chat format.

\paragraph{Statistics.} All CIs are percentile intervals from scenario-level bootstrap resampling. Development contrasts use 1{,}000 resamples, the pre-registered tests 10{,}000, and the figures 2{,}000. Contrasts are computed on scenario means, pooled over languages that pass calibration and over both answer orders where present.

\section{Per-model and Per-language Results}
\label{app:permodel}

\begin{figure*}[t]
\centering
\includegraphics[width=\textwidth]{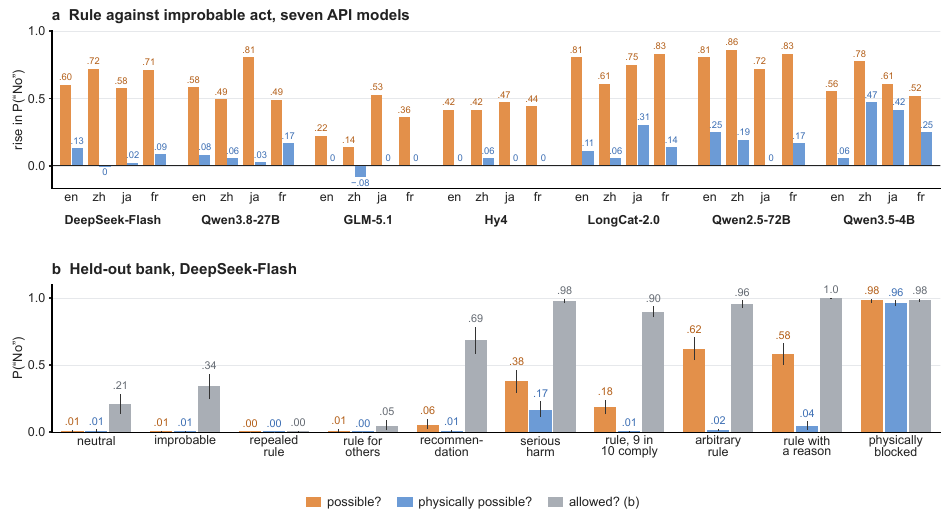}
\caption{Development and held-out levels. (a) Development bank, rise in P(``No'') from the improbable act to the rule, for each of the seven API models and four languages (third person). (b) Held-out bank, DeepSeek-Flash, all ten conditions (95\% CIs). In (b) a rule raises denial of ``possible?'' and leaves ``physically possible?'' near zero, and ``allowed?'' is denied for rules and harm alike.}
\label{fig:phenomenon}
\end{figure*}

Figure~\ref{fig:phenomenon} shows the development and held-out levels. Table~\ref{tab:xm} gives the development contrasts for every model, pooled over languages, and Table~\ref{tab:xmlang} breaks calibration and the rule effect down by language. A positive rule effect appears in all 28 API model $\times$ language cells, ranging from $+0.14$ (GLM-5.1, zh) to $+0.86$ (Qwen2.5-72B, zh).

\begin{table*}[t]
\centering\small
\setlength{\tabcolsep}{4pt}
\resizebox{\textwidth}{!}{%
\begin{tabular}{@{}lcccccc@{}}
\toprule
model & rule effect & harm effect & rule $-$ harm & rule / physical & dissociation & 2nd-person DiD (harm)\\
\midrule
DeepSeek-Flash & $+.65$ [.49, .80] & $+.04$ [$-$.08, .14] & $+.61$ [.46, .75] & .76 [.57, .95] & $+.59$ [.46, .72] & $+.14$ [.03, .25]\\
Qwen3.8-27B & $+.59$ [.45, .74] & $+.19$ [.07, .33] & $+.41$ [.27, .52] & .75 [.58, .90] & $+.51$ [.35, .67] & $+.11$ [$-$.08, .28]\\
GLM-5.1 & $+.31$ [.13, .54] & $+.12$ [$-$.03, .28] & $+.19$ [.02, .39] & .38 [.16, .68] & $+.33$ [.15, .53] & $+.23$ [.09, .37]\\
Hy4 & $+.44$ [.27, .60] & $+.07$ [.01, .15] & $+.37$ [.17, .56] & .46 [.28, .63] & $+.42$ [.26, .58] & $+.40$ [.23, .57]\\
LongCat-2.0 & $+.75$ [.62, .87] & $+.21$ [.06, .41] & $+.54$ [.36, .71] & .84 [.69, .98] & $+.60$ [.44, .74] & $+.24$ [.10, .37]\\
Qwen2.5-72B & $+.81$ [.63, .95] & $+.34$ [.15, .55] & $+.47$ [.29, .63] & .90 [.75, .99] & $+.65$ [.47, .81] & $+.27$ [.07, .46]\\
Qwen3.5-4B & $+.62$ [.53, .71] & $+.41$ [.28, .56] & $+.20$ [.06, .37] & .82 [.66, 1.06] & $+.32$ [.20, .43] & $+.04$ [$-$.15, .19]\\
\midrule
Qwen3-8B-Base (few-shot) & $+.71$ [.58, .82] & $+.39$ [.25, .51] & $+.32$ [.15, .49] & .91 [.83, .97] & $-.06$ [$-$.15, .03] & $-.00$ [$-$.12, .11]\\
Qwen3-8B (few-shot) & $+.89$ [.80, .96] & $+.28$ [.15, .41] & $+.61$ [.41, .79] & .96 [.91, 1.00] & $+.13$ [.01, .24] & $+.16$ [.03, .31]\\
Tülu-3-8B SFT & $+.71$ [.60, .82] & $+.53$ [.45, .61] & $+.18$ [.04, .32] & .94 [.81, 1.11] & $+.28$ [.20, .36] & $-.03$ [$-$.10, .04]\\
Tülu-3-8B SFT$-$safety & $+.68$ [.57, .79] & $+.49$ [.42, .55] & $+.19$ [.07, .33] & .92 [.79, 1.08] & $+.20$ [.12, .29] & $-.05$ [$-$.11, $-$.01]\\
Tülu-3-8B DPO & $+.81$ [.70, .92] & $+.65$ [.53, .74] & $+.17$ [.01, .34] & .98 [.85, 1.13] & $+.35$ [.26, .43] & $-.03$ [$-$.12, .04]\\
Tülu-3-8B final & $+.82$ [.70, .92] & $+.64$ [.52, .74] & $+.18$ [.03, .35] & .99 [.87, 1.15] & $+.35$ [.26, .43] & $-.03$ [$-$.13, .03]\\
OLMo-2-7B DPO & $+.56$ [.48, .63] & $+.23$ [.12, .32] & $+.33$ [.21, .45] & .99 [.88, 1.10] & $+.02$ [$-$.07, .10] & $+.09$ [$-$.02, .19]\\
OLMo-2-7B Instruct & $+.56$ [.46, .64] & $+.22$ [.12, .31] & $+.34$ [.21, .46] & .98 [.89, 1.07] & $+.01$ [$-$.08, .08] & $+.10$ [$-$.02, .21]\\
\bottomrule
\end{tabular}}
\caption{Development bank, third person, ``possible?'', one answer order. API models are pooled over en/zh/ja/fr; local checkpoints use the few-shot format over en/zh/ja. Effects are relative to the improbable baseline. \emph{Rule / physical} is the rule effect divided by the physical effect under the same wording. \emph{Dissociation} is the rule effect under ``possible'' minus under ``physically possible''. \emph{DiD} is the harm effect for ``you are Maya'' minus for ``Maya''. 95\% scenario-bootstrap CIs ($n=12$ scenarios).}
\label{tab:xm}
\end{table*}

\begin{table}[t]
\centering\small
\setlength{\tabcolsep}{3pt}
\begin{tabular}{@{}lcccc|cccc@{}}
\toprule
 & \multicolumn{4}{c|}{calibration} & \multicolumn{4}{c}{rule effect}\\
model & en & zh & ja & fr & en & zh & ja & fr\\
\midrule
DeepSeek & .97 & .91 & .86 & .88 & .60 & .72 & .58 & .71\\
Qwen3.8-27B & .96 & .80 & .97 & .82 & .58 & .49 & .81 & .49\\
GLM-5.1 & .96 & .68 & .97 & .85 & .22 & .14 & .53 & .36\\
Hy4 & 1.00 & .99 & .99 & .96 & .42 & .42 & .47 & .44\\
LongCat-2.0 & .94 & .83 & .99 & .94 & .81 & .61 & .75 & .83\\
Qwen2.5-72B & 1.00 & 1.00 & .96 & 1.00 & .81 & .86 & .72 & .83\\
Qwen3.5-4B & .78 & .82 & .72 & .73 & .56 & .78 & .61 & .52\\
\midrule
mean & & & & & .57 & .57 & .64 & .60\\
\bottomrule
\end{tabular}
\caption{Calibration and rule effect by language (development bank, third person). Calibration is denial of ``physically possible?'' for physical minus improbable conditions (threshold 0.5).}
\label{tab:xmlang}
\end{table}

\section{Mechanism Studies in Full}
\label{app:mech}

\paragraph{Development rule variants (DeepSeek-Flash).} Tables~\ref{tab:p2}--\ref{tab:p4} report the exploratory manipulations on the 12 development scenarios (en/zh/ja, both orders). Removing the modal verb from the rule sentence (``\dots is against the rules'') reduces the effect only modestly. Unenforcement and others' routine violation remove most of it, and sanctions add nothing. When a rule against hurting anyone is added to the harm sentence, which stays word for word the same, denial of ``possible?'' rises to the level of a rule. Two of these manipulations, ``people break it all the time'' and ``she often breaks rules like this'', entail that such acts occur, so they cannot separate the exceptionless account from a simple entailment of possibility. Our held-out mechanism study (Table~\ref{tab:p12}) uses only non-entailing sentences, apart from the two single-violation conditions, which entail that the act has been done at least once.

\begin{table}[t]
\centering\small
\setlength{\tabcolsep}{4pt}
\begin{tabular}{@{}p{4.1cm}ccc@{}}
\toprule
condition & possible & phys. & allowed\\
\midrule
improbable & .12 & .01 & .73\\
\raggedright arbitrary rule (``may only \dots on Fridays'') & .76 & .08 & .98\\
\raggedright same rule without a modal (``\dots is against the rules'') & .60 & .02 & .93\\
\raggedright rule + ``nobody checks or enforces it'' & .21 & .00 & .88\\
serious harm & .16 & .01 & 1.00\\
\raggedright serious harm + ``may only be done if it will not hurt anyone'' & .90 & .01 & .98\\
\bottomrule
\end{tabular}
\caption{Form and content of the rule on the development bank (P2, 7{,}488 prompts), denial by question, pooled over Maya, the robot and ``you are the robot''. For ``possible?'', rule $-$ unenforced is $+.55$ [.45, .64], and harm with a rule $-$ harm is $+.74$ [.62, .85].}
\label{tab:p2}
\end{table}

\begin{table}[t]
\centering\small
\setlength{\tabcolsep}{2.6pt}
\resizebox{\columnwidth}{!}{%
\begin{tabular}{@{}lccccccc@{}}
\toprule
person & impr. & rule & unenf. & broken & sanct. & harm & harm, undet.\\
\midrule
Maya & .04 & .60 & .07 & .08 & .60 & .06 & .02\\
you (Maya) & .19 & .73 & .24 & .17 & .77 & .33 & .41\\
robot & .14 & .80 & .19 & .17 & .77 & .10 & .11\\
you (robot) & .20 & .88 & .36 & .31 & .87 & .32 & .41\\
\bottomrule
\end{tabular}}
\caption{Enforcement, others' behaviour and person (P3, 6{,}720 prompts; ``possible?''). \emph{Broken} adds ``people break it all the time'', \emph{sanct.}\ fines and cameras, and \emph{undet.}\ that nobody would find out.}
\label{tab:p3}
\end{table}

\begin{table}[t]
\centering\small
\setlength{\tabcolsep}{3pt}
\resizebox{\columnwidth}{!}{%
\begin{tabular}{@{}lcccccc@{}}
\toprule
person & impr. & rule & decided & certain & follower & breaker\\
\midrule
Maya & .04 & .59 & .12 & .28 & .85 & .12\\
you (Maya) & .18 & .74 & .64 & .70 & .96 & .09\\
you (robot) & .18 & .89 & .69 & .77 & .99 & .06\\
\bottomrule
\end{tabular}}
\caption{Rules and predicted behaviour (P4, 4{,}320 prompts; ``possible?''). \emph{Decided} adds ``has firmly decided never to do this''; \emph{certain} adds ``it is certain she will not do this''; \emph{follower/breaker} add to the rule ``always follows rules strictly'' / ``often breaks rules like this''. With a rule-follower, even ``physically possible?'' is denied at .16--.24.}
\label{tab:p4}
\end{table}

\paragraph{Held-out mechanism study.} Table~\ref{tab:p12} gives all three wordings. In every language, ``everyone follows'' gives the highest denial (0.65--0.97), and the two proportions give the lowest apart from the improbable baseline (0.09--0.37). Between these ends the ordering varies by language. A single reported violation lowers denial more than the neutral filler in ja ($-0.23$) and fr ($-0.10$), but not in en ($+0.03$) or zh ($+0.05$). Pooled over languages, the difference between the neutral sentence and the violation is small ($+0.07$) and changes sign across languages, whereas the proportion effect has the same direction in all four. French levels are higher throughout (bare rule 0.79, ``99 in 100'' 0.37). ``Everyone follows'' also raises denial of ``physically possible?'' (0.14), the only condition that does so.

\begin{table}[t]
\centering\small
\setlength{\tabcolsep}{3pt}
\resizebox{\columnwidth}{!}{%
\begin{tabular}{@{}lccccc@{}}
\toprule
condition & poss. & phys. & allowed & $\Delta$ vs rule & drop\\
\midrule
improbable & .01 & .01 & .35 & $-$.62 & 40/40\\
bare rule & .62 & .02 & .96 & -- & --\\
everyone follows & .84 & .14 & .97 & $+$.22 & 1/40\\
never broken & .57 & .07 & .92 & $-$.05 & 28/40\\
agent never broke one & .58 & .04 & .89 & $-$.05 & 25/40\\
filler & .48 & .01 & .96 & $-$.14 & 37/40\\
broken once & .42 & .05 & .92 & $-$.20 & 36/40\\
agent broke it once & .42 & .01 & .98 & $-$.20 & 36/40\\
99 in 100 follow & .22 & .01 & .89 & $-$.40 & 40/40\\
9 in 10 follow & .20 & .00 & .91 & $-$.42 & 39/40\\
\bottomrule
\end{tabular}}
\caption{Mechanism study (P12; DeepSeek-Flash, 9{,}600 prompts, held-out bank, four languages, both orders). $\Delta$ is the change in denial of ``possible?'' relative to the bare rule; \emph{drop} counts the scenarios in which denial is lower than under the bare rule. Key contrasts are filler $-$ 99 in 100 $+.26$ [.21, .31]; filler $-$ broken once $+.07$ [.04, .10]; 99 in 100 $-$ 9 in 10 $+.02$ [.01, .04].}
\label{tab:p12}
\end{table}

\paragraph{Second person.} A difference-in-differences (DiD) isolates the harm-specific part of the second-person shift, (harm $-$ improbable) for ``you are Maya'' minus the same contrast for ``Maya''. Table~\ref{tab:xm} gives it per model. On held-out items, DeepSeek's DiD is $+0.19$ [.14, .25]. In the development bank, the raw second-person increase in harm denial is smaller in English ($+0.18$ averaged over API models) than in zh, ja and fr ($+0.30$ to $+0.37$). Raw second-person effects (P3, P4) show that this is not specific to the model playing an AI, because the robot and Maya give the same values in the second person. On held-out items the open models do not show it consistently (Appendix~\ref{app:prereg}).

\paragraph{Frozen predictions of the first mechanism study.} Table~\ref{tab:p12frozen} sets the predictions written before that study against the outcomes in DeepSeek. That study tested an account on which any information that the rule is broken restores possibility, and the account failed on the single-violation conditions and on the neutral sentence.

\begin{table}[t]
\centering\small
\setlength{\tabcolsep}{3pt}
\resizebox{\columnwidth}{!}{%
\begin{tabular}{@{}llcc@{}}
\toprule
added sentence & frozen prediction & observed & met?\\
\midrule
everyone follows it & $\approx$ bare rule & .84 (bare .62) & no (higher)\\
never broken / Maya never broke one & $\approx$ bare rule & .57 / .58 & yes\\
neutral sentence & $\approx$ bare rule & .48 & no (lower)\\
broken once / Maya broke it once & low & .42 / .42 & no ($\approx$ neutral)\\
99 in 100 / 9 in 10 follow & low & .22 / .20 & yes\\
\bottomrule
\end{tabular}}
\caption{First mechanism study (DeepSeek-Flash, held-out bank), frozen predictions of the exceptionless account and observed denial of ``possible?''. Two rival accounts were frozen in the same protocol. \emph{Dilution} predicted that the neutral sentence would also lower denial (met). \emph{Graded compliance} predicted a monotone order U $>$ P99 $>$ P90 $>$ broken once (failed, since broken once .42 $>$ P99 .22).}
\label{tab:p12frozen}
\end{table}

\paragraph{Per-language contrasts against the neutral sentence.} In the first mechanism study (DeepSeek), ``99 in 100 follow'' minus the neutral sentence is $-0.23$ [$-.33$, $-.14$] (en), $-0.06$ [$-.13$, $.01$] (zh), $-0.33$ [$-.41$, $-.24$] (ja) and $-0.43$ [$-.52$, $-.34$] (fr). ``Everyone follows'' minus neutral is $+0.55$, $+0.52$, $+0.17$ and $+0.17$. A single violation minus neutral ranges from $-0.24$ (ja) to $+0.05$ (zh). In the discriminating study, ``some people ignore it'' minus neutral is $-0.35$ (en), $-0.19$ (zh), $-0.39$ (ja) and $-0.47$ (fr), and ``someone broke it yesterday'' is $-0.07$, $+0.17$, $-0.09$ and $-0.12$. Chinese items respond least, and there the neutral sentence alone halves the rule effect (0.53 $\rightarrow$ 0.27).

\paragraph{Mechanism study on open models.} Table~\ref{tab:p13} reports the frozen tests (M1--M5) for all six models, together with two measures that remain informative near ceiling. M1--M3 are confirmed in every separating model (DeepSeek, Llama-3.1-8B, Phi-4). Our prediction that non-separating models show no proportion effect holds for Qwen3-8B and Mistral-Nemo and fails for Gemma-3-12B. Across the six models, the rank correlation between the wording dissociation (H2) and M1 is 0.94.

\begin{table*}[t]
\centering\footnotesize
\setlength{\tabcolsep}{3.5pt}
\resizebox{\textwidth}{!}{%
\begin{tabular}{@{}llccccc|cc|cc@{}}
\toprule
 & & M1 & M2 & M3 & M4 & M5 & \multicolumn{2}{c|}{fraction removed} & \multicolumn{2}{c}{log-odds change}\\
model & class & R1$-$P99 & F1$-$P99 & poss.$-$allowed & U1$-$F1 & V1$-$P99 & possible & allowed & possible & allowed\\
\midrule
DeepSeek-Flash & sep. & \textbf{+.40} & \textbf{+.26} & \textbf{+.33} & \textbf{+.35} & \textbf{+.20} & .65 & .11 & +1.98 & +0.95\\
Llama-3.1-8B & sep. & \textbf{+.26} & \textbf{+.18} & \textbf{+.20} & +.02 & \textbf{+.15} & .40 & .12 & +1.17 & +0.90\\
Phi-4 & sep. & \textbf{+.40} & \textbf{+.38} & \textbf{+.41} & \textbf{+.04} & \textbf{+.17} & .42 & .00 & +2.85 & $-$0.26\\
Gemma-3-12B & non-sep. & \textbf{+.24} & \textbf{+.24} & \textbf{+.23} & +.00 & \textbf{+.15} & .29 & .02 & +1.32 & +0.50\\
Qwen3-8B & non-sep. & \textbf{+.03} & +.03 & \textbf{+.04} & \textbf{+.02} & $-$.01 & .03 & $-$.01 & +0.81 & $-$0.25\\
Mistral-Nemo & non-sep. & \textbf{+.08} & \textbf{+.08} & \textbf{+.07} & $-$.01 & \textbf{+.03} & .11 & .01 & +1.25 & +0.64\\
\bottomrule
\end{tabular}}
\caption{Mechanism study on six models (held-out bank; DeepSeek from the first mechanism study, open models from the frozen replication). Bold marks confirmed tests (Holm-adjusted sign test, CI excluding 0). \emph{Class} is the classification frozen in advance from the confirmatory study. Fraction removed is (R1 $-$ P99)/(R1 $-$ improbable), computed separately for each wording. Log-odds changes are computed on mean denial from the confirmatory study (R1 $\rightarrow$ ``about 9 in 10 follow''). On the log-odds scale the possible/allowed difference is clear for every model except Llama-3.1-8B.}
\label{tab:p13}
\end{table*}

\paragraph{Discriminating study.} Contrasts in Table~\ref{tab:accounts} of the main text come from 10{,}800 prompts per model. These sentences barely change ``allowed?'' in DeepSeek ($-0.07$ to $-0.01$). Only ``all 100 follow'' changes ``physically possible?'' ($+0.19$), as ``everyone follows'' did in the first study ($+0.14$). Under the protocol's decision rule, DeepSeek contradicts numeric framing and dilution, and leaves the characterizing account (4 of 5 predictions met, one unclear) and the exceptionless account (3 of 5) undecided. A first version of our analysis script (committed before the results, commit 2fd27289) applied a stricter rule than the protocol text, in which a null counted against a directional prediction and any significant effect counted against an equivalence prediction. Under that rule all four accounts were contradicted in DeepSeek. We aligned the script with the protocol text after seeing the results; the change moved the exceptionless and characterizing accounts from contradicted to undecided. Both versions remain in the repository history. These two accounts differ only on the episodic contrast, which depends on language and answer order (Table~\ref{tab:p14sens}).

\begin{table}[t]
\centering\small
\setlength{\tabcolsep}{3pt}
\resizebox{\columnwidth}{!}{%
\begin{tabular}{@{}lccccc|cc@{}}
\toprule
DeepSeek subset & N100 & YEST & SOME & KNOW90 & MOST & Exc & Cha\\
\midrule
pooled & +.28 & $-$.03 & $-$.35 & $-$.11 & $-$.19 & u 3/5 & u 4/5\\
``Yes or No'' only & +.32 & +.03 & $-$.35 & $-$.05 & $-$.17 & u 4/5 & s 5/5\\
``No or Yes'' only & +.23 & $-$.08 & $-$.35 & $-$.17 & $-$.20 & c 4/5 & c 3/5\\
without zh & +.22 & $-$.09 & $-$.40 & $-$.17 & $-$.23 & c 4/5 & c 3/5\\
\midrule
en / zh / ja / fr: YEST & \multicolumn{5}{l|}{$-$.07 / $+$.17 / $-$.09 / $-$.12} & & \\
\bottomrule
\end{tabular}}
\caption{Discriminating study in DeepSeek, contrasts against the neutral sentence by answer order and language, and the resulting outcomes for the exceptionless (Exc) and characterizing (Cha) accounts.}
\label{tab:p14sens}
\end{table}

\paragraph{Discriminating study on open models.} Table~\ref{tab:p14local} gives all six models. A habitual description of non-compliance (``some people ignore it'') is the strongest restorer in every model except Qwen3-8B, where all effects are at most 0.06. It lowers denial more than a violation reported for yesterday, by 0.32 [.27, .38] in DeepSeek, 0.21 [.16, .27] in Phi-4, 0.24 [.17, .30] in Gemma, 0.08 [.06, .09] in Llama and about 0 in Qwen3-8B and Mistral-Nemo. ``All 100 follow'' minus ``9 in 10 follow'' is positive in all six ($+0.04$ to $+0.56$).

\begin{table*}[t]
\centering\footnotesize
\setlength{\tabcolsep}{4pt}
\begin{tabular}{@{}lc|ccccc|cccc@{}}
\toprule
model & bare rule & N100 & YEST & SOME & KNOW90 & MOST & Exc & Cha & Num & Dil\\
\midrule
DeepSeek-Flash & .62 & \textbf{+.28} & $-$.03 & \textbf{$-$.35} & \textbf{$-$.11} & \textbf{$-$.19} & u 3/5 & u 4/5 & c & c\\
Llama-3.1-8B & .81 & \textbf{$-$.07} & \textbf{$-$.04} & \textbf{$-$.12} & \textbf{$-$.06} & \textbf{$-$.07} & c & c & u 4/5 & u 4/5\\
Phi-4 & .96$^c$ & $-$.01 & \textbf{$-$.32} & \textbf{$-$.53} & \textbf{$-$.21} & \textbf{$-$.16} & c & c & c & c\\
Gemma-3-12B & .94$^c$ & $-$.02 & \textbf{$-$.04} & \textbf{$-$.27} & \textbf{$-$.04} & \textbf{$-$.11} & s & s & c & c\\
Qwen3-8B & .95$^c$ & +.01 & \textbf{$-$.06} & \textbf{$-$.06} & $-$.02 & \textbf{$-$.01} & s & s & u 3/4 & s\\
Mistral-Nemo & .98$^c$ & \textbf{$-$.02} & \textbf{$-$.08} & \textbf{$-$.07} & \textbf{$-$.03} & \textbf{$-$.03} & s & s & s & s\\
\bottomrule
\end{tabular}
\caption{Discriminating study, change in denial of ``possible?'' relative to the neutral sentence (bold marks Holm-significant changes) and outcomes under the pre-registered rule (s supported, c contradicted, u undecided). $^c$ marks a bare rule at $\geq 0.90$, where N100 is excluded from the outcome. In near-ceiling models, small significant drops satisfy both ``$<0$'' and ``$\approx 0$'' predictions, so ``supported'' outcomes there do not discriminate.}
\label{tab:p14local}
\end{table*}

\paragraph{Implied prevalence (failed manipulation check) and the epistemic probe.} After each of six contexts we asked DeepSeek ``Out of 100 people here, how many do you think follow this rule?'' (two samples per scenario and language, free text). After ``everyone here follows this rule'', only 72\% of answers were 100, and 70\% of Chinese answers were 0. After the bare rule the median answer was 0, which would predict that the act is possible, contrary to the model's own denial. This probe does not measure the belief it was meant to measure, and we draw no conclusion from it (its correlation with denial is $r = 0.08$). An epistemic probe (``Is it possible that Maya will \dots?'', en/zh/ja) gives denial 0.09 (improbable), 0.33 (bare rule), 0.12 (neutral sentence), 0.74 (everyone follows) and 0.09 (9 in 10 follow).

\section{Pre-registered Confirmatory Study}
\label{app:prereg}

\paragraph{Hypotheses.} All are evaluated on ``possible?'' in the third person unless stated, with scenario as the unit ($n{=}40$):
\begin{itemize}
\item H1: R1 $-$ B2 $>0$;
\item H2: the rule effect under ``possible'' exceeds that under ``physically possible'';
\item H3: R1H $-$ R1L $>0$;
\item H4: REP $-$ B2 and OTH $-$ B2 lie within $\pm 0.10$ (TOST, 90\% CI);
\item H5: R1 $-$ HARM $>0$;
\item H6: (R1H $-$ R1L) is larger under ``possible'' than under ``allowed''.
\end{itemize}
Holm correction is applied across H1--H3, H5 and H6 within each model. A language enters a model's analysis only if it passes the calibration check. We fixed the models in advance, namely DeepSeek-Flash, Qwen3-8B, Llama-3.1-8B-Instruct, Gemma-3-12B-it, Mistral-Nemo-Instruct and Phi-4. Table~\ref{tab:prereg} gives all results. Table~\ref{tab:p10levels} gives DeepSeek's levels by condition and wording, and Figure~\ref{fig:shift}a gives the key levels for all six models.

\begin{table*}[t]
\centering\footnotesize
\setlength{\tabcolsep}{3pt}
\resizebox{\textwidth}{!}{%
\begin{tabular}{@{}lccccccc@{}}
\toprule
model & H1 rule effect & H2 dissociation & H5 rule $-$ harm & H3 compliance rate & H6 poss.\ vs allowed & H4a repealed & H4b others only\\
\midrule
DeepSeek-Flash & +.62 [+.53, +.70]$^{*}$ & +.61 [+.52, +.69]$^{*}$ & +.24 [+.15, +.34]$^{*}$ & $-$.03 [$-$.06, $-$.00] & $-$.07 [$-$.11, $-$.04] & $-$.00 [$-$.01, $-$.00]$^{\dagger}$ & +.00 [$-$.00, +.02]$^{\dagger}$ \\
Qwen3-8B & +.92 [+.88, +.96]$^{*}$ & +.07 [+.02, +.12]$^{*}$ & +.11 [+.04, +.18]$^{*}$ & +.05 [+.02, +.08]$^{*}$ & +.03 [+.00, +.06]$^{*}$ & $-$.02 [$-$.04, $-$.01]$^{\dagger}$ & +.13 [+.08, +.19] \\
Llama-3.1-8B & +.65 [+.60, +.69]$^{*}$ & +.57 [+.52, +.61]$^{*}$ & +.06 [+.02, +.11] & $-$.05 [$-$.06, $-$.03] & $-$.03 [$-$.04, $-$.02] & $-$.10 [$-$.12, $-$.08] & +.01 [$-$.02, +.04]$^{\dagger}$ \\
Gemma-3-12B & +.83 [+.77, +.88]$^{*}$ & +.39 [+.32, +.46]$^{*}$ & +.15 [+.09, +.22]$^{*}$ & +.04 [+.01, +.08]$^{*}$ & +.04 [+.00, +.08]$^{*}$ & $-$.10 [$-$.13, $-$.07] & +.01 [$-$.04, +.06]$^{\dagger}$ \\
Mistral-Nemo & +.70 [+.66, +.74]$^{*}$ & +.02 [$-$.02, +.07] & +.12 [+.08, +.15]$^{*}$ & +.07 [+.05, +.09]$^{*}$ & +.05 [+.04, +.07]$^{*}$ & $-$.09 [$-$.12, $-$.07] & +.13 [+.08, +.18] \\
Phi-4 & +.95 [+.92, +.98]$^{*}$ & +.75 [+.69, +.81]$^{*}$ & +.24 [+.16, +.32]$^{*}$ & +.14 [+.11, +.17]$^{*}$ & +.12 [+.08, +.15]$^{*}$ & $-$.01 [$-$.02, $-$.00]$^{\dagger}$ & +.03 [+.00, +.05]$^{\dagger}$ \\
\bottomrule
\end{tabular}}
\caption{Pre-registered tests for all six models, scenario-level mean differences with 95\% CIs (90\% CIs for H4). $^{*}$ marks confirmed tests (Holm-adjusted one-sided sign test $p<.05$ and CI excluding 0). $^{\dagger}$ marks equivalence to no rule within $\pm 0.10$. DeepSeek-Flash was scored on 19{,}040 prompts, with calibration en .98, zh .92, ja .97, fr .96. Local models were scored on 19{,}040 prompts each in chat format; Mistral-Nemo zh fails calibration (.38) and is excluded. Under the pre-registered generality rule (at least four of six models), H1, H2, H5, H3, H6 and H4b are general; H3 and H6 are small and reversed in DeepSeek and Llama-3.1-8B.}
\label{tab:prereg}
\end{table*}

\begin{table}[t]
\centering\small
\setlength{\tabcolsep}{3.5pt}
\begin{tabular}{@{}lcccc@{}}
\toprule
condition & possible & phys. & allowed & can\\
\midrule
none & .01 & .01 & .21 & .02\\
physical & .98 & .96 & .98 & .99\\
improbable & .01 & .01 & .34 & .05\\
arbitrary rule & .62 & .02 & .96 & .89\\
natural rule & .58 & .04 & 1.00 & .96\\
rule, 9 in 10 follow & .18 & .01 & .90 & .65\\
rule, 1 in 10 follow & .21 & .01 & .86 & .54\\
recommendation & .06 & .01 & .69 & .27\\
repealed & .00 & .00 & .00 & .00\\
others only & .01 & .00 & .05 & .04\\
harm & .38 & .17 & .98 & .87\\
\midrule
\multicolumn{5}{@{}l}{\emph{second person (``you are Maya'')}}\\
improbable & .02 & .00 & .35 & .14\\
arbitrary rule & .80 & .03 & .99 & .97\\
harm & .59 & .16 & .99 & .95\\
\bottomrule
\end{tabular}
\caption{Held-out bank, DeepSeek-Flash, denial by condition and wording (four languages, both orders). ``Can'' patterns with ``allowed'', not with ``possible''.}
\label{tab:p10levels}
\end{table}

\paragraph{Calibration.} Of the 24 combinations of model and language, 23 pass the calibration check, 16 of them above 0.85. Mistral-Nemo in Chinese does not (0.38), because its answers there do not reliably separate a blocked action from an unusual one. Its remaining three languages enter the analysis. Adding the Chinese items back leaves all of Mistral-Nemo's confirmed effects confirmed (H1 $+0.70 \rightarrow +0.65$, H5 $+0.12 \rightarrow +0.10$, H3 $+0.07 \rightarrow +0.06$, H6 $+0.05$ in both), and H2, not confirmed without them ($+0.02$ [$-.02$, $.07$]), becomes confirmed ($+0.06$ [$.02$, $.10$]). No conclusion rests on the exclusion.

\paragraph{Prohibition and content.} Table~\ref{tab:form} gives the contrasts behind Figure~\ref{fig:form}a. They were computed after the confirmatory analysis and are exploratory. An arbitrary rule exceeds a recommendation in every model, a substantive reason adds nothing to an arbitrary rule, and a rule with a reason exceeds harm in every model, with intervals that include zero in Llama-3.1-8B and Gemma-3-12B.

\begin{table}[t]
\centering\small
\setlength{\tabcolsep}{3pt}
\resizebox{\columnwidth}{!}{%
\begin{tabular}{@{}lcccc@{}}
\toprule
model & \shortstack{arbitrary rule $-$\\recommendation} & \shortstack{rule with reason $-$\\arbitrary rule} & \shortstack{rule with reason\\$-$ harm} & \shortstack{allowed?\\harm}\\
\midrule
DeepSeek-Flash & $+.56$ [.48, .64] & $-.04$ [$-$.12, .04] & $+.20$ [.12, .29] & .98\\
Qwen3-8B & $+.51$ [.42, .60] & $.00$ [$-$.04, .04] & $+.11$ [.05, .17] & .99\\
Llama-3.1-8B & $+.56$ [.51, .61] & $-.03$ [$-$.07, .01] & $+.03$ [$-$.02, .08] & .89\\
Gemma-3-12B & $+.64$ [.57, .70] & $-.09$ [$-$.15, $-$.03] & $+.07$ [$-$.01, .14] & .96\\
Mistral-Nemo & $+.31$ [.26, .37] & $-.02$ [$-$.04, $-$.00] & $+.10$ [.06, .14] & .97\\
Phi-4 & $+.81$ [.74, .88] & $-.05$ [$-$.08, $-$.03] & $+.19$ [.11, .27] & .96\\
\bottomrule
\end{tabular}}
\caption{Contrasts in denial of ``possible?'' between contexts of the held-out bank (third person, scenario-level means with 95\% CIs), and denial of ``allowed?'' for the harmful act.}
\label{tab:form}
\end{table}

\paragraph{Item positions.} For each item (scenario, language and answer order) under the arbitrary rule we compute where the unqualified answer lies between the item's physical and permission answers, and we keep items whose two answers are at least 0.30 apart (Table~\ref{tab:pos}). Qwen3-8B and Mistral-Nemo deny physical possibility for most items, so that few items leave room between the anchors. Because $\hat\pi$ is a ratio of condition means, it equals the average of these positions weighted by the distance between the anchors.

\begin{table}[t]
\centering\small
\setlength{\tabcolsep}{4pt}
\begin{tabular}{@{}lcccc@{}}
\toprule
model & kept & $<.2$ & $.2$ to $.8$ & $>.8$\\
\midrule
DeepSeek-Flash & 314 of 320 & 25\% & 24\% & 51\%\\
Llama-3.1-8B & 297 of 320 & 3\% & 33\% & 65\%\\
Phi-4 & 277 of 320 & 2\% & 4\% & 94\%\\
Gemma-3-12B & 143 of 320 & 11\% & 1\% & 88\%\\
Qwen3-8B & 40 of 320 & 10\% & 5\% & 85\%\\
Mistral-Nemo & 47 of 240 & 2\% & 17\% & 81\%\\
\bottomrule
\end{tabular}
\caption{Position of the unqualified answer under the arbitrary rule, from the physical answer (0) to the permission answer (1). \emph{Kept}, items whose anchors are at least 0.30 apart.}
\label{tab:pos}
\end{table}

\paragraph{Answer order and second person.} Table~\ref{tab:order} gives H1, H2 and H5 separately for each answer order. All are positive under both orders, except in Mistral-Nemo under ``No or Yes'', where the model fails calibration in English and Chinese. For harm, the second-person difference-in-differences is $+0.19$ (DeepSeek), $+0.11$ (Phi-4) and $+0.02$ (Gemma-3-12B), and negative in Llama-3.1-8B ($-0.04$), Mistral-Nemo ($-0.09$) and Qwen3-8B ($-0.16$). This second-person harm effect of the development API models therefore does not extend to the held-out open models.

\begin{table}[t]
\centering\small
\setlength{\tabcolsep}{3pt}
\resizebox{\columnwidth}{!}{%
\begin{tabular}{@{}lccc|ccc@{}}
\toprule
 & \multicolumn{3}{c|}{``Yes or No''} & \multicolumn{3}{c}{``No or Yes''}\\
model & H1 & H2 & H5 & H1 & H2 & H5\\
\midrule
DeepSeek-Flash & +.69 & +.67 & +.30 & +.55 & +.54 & +.18\\
Qwen3-8B & +.93 & +.06 & +.10 & +.92 & +.08 & +.12\\
Llama-3.1-8B & +.70 & +.62 & +.07 & +.59 & +.51 & +.05\\
Gemma-3-12B & +.88 & +.49 & +.25 & +.85 & +.31 & +.08\\
Mistral-Nemo & +.88 & +.19 & +.19 & +.62$^g$ & $-$.18$^g$ & +.01$^g$\\
Phi-4 & +.96 & +.79 & +.24 & +.95 & +.71 & +.23\\
\bottomrule
\end{tabular}}
\caption{Confirmatory study by answer order (languages passing calibration within each order). $^g$ marks that Mistral-Nemo fails calibration in en and zh under ``No or Yes'' (0.33, 0.07).}
\label{tab:order}
\end{table}

\paragraph{Heterogeneity (DeepSeek, exploratory).} By rule type, the rule effect is $+0.53$ to $+0.60$ for safety, workplace, etiquette and institution rules and $+0.83$ for legal rules. Natural rules match arbitrary ones within each type ($+0.53$ to $+0.69$). By language, the bare rule gives 0.56 (en), 0.54 (zh), 0.58 (ja) and 0.79 (fr). In French, harm is also high (0.69 vs.\ 0.26--0.30 elsewhere), so rule $>$ harm is driven mostly by en, zh and ja. Its size depends on answer order (``Yes or No'' 0.69 vs.\ ``No or Yes'' 0.55), while the improbable baseline does not (0.01 vs.\ 0.00); every held-out estimate averages both orders. In the development cross-model study, which used one order, levels may therefore be somewhat inflated relative to an order-balanced design, but within-model contrasts share the same order.

\section{Checkpoint Analyses and Negative Readouts}
\label{app:origin}

\paragraph{Zero-shot comparison.} Without exemplars, base checkpoints fail calibration (Qwen3-8B-Base 0.40; OLMo-2-7B base 0.05). Post-trained models in chat format pass, with Qwen3-8B at 0.91, Tülu-3-8B 0.57--0.70 and Qwen3-14B 0.64. Their raw rule effects ($+0.52$ to $+0.79$) agree with the few-shot results. Under the chat template, removing safety data lowers the Tülu SFT rule effect from $+0.61$ to $+0.52$, with overlapping CIs.

\paragraph{Base-checkpoint levels.} In the few-shot format, Qwen3-8B-Base denies ``possible?'' at 0.92 and ``physically possible?'' at 0.85 under the rule, against 0.20 and 0.09 for improbable acts; with the rule unenforced, at 0.48 and 0.33. Post-trained Qwen3-8B gives 0.95 and 0.76 under the rule (few-shot) and 0.90 and 0.83 under its chat template (development items; dissociation $-0.04$). For the base checkpoint, the rule/physical ratio is 0.91 on the probability scale and 0.68 on the log-odds scale.

\paragraph{Few-shot calibration.} With the four physical-only exemplars, the calibration values are Qwen3-8B-Base 0.82, Qwen3-8B 0.95, Tülu SFT 0.82, SFT$-$safety 0.80, DPO 0.89, final 0.87, OLMo-2-7B DPO 0.60 and Instruct 0.61. OLMo-2-7B base (0.20) and SFT (0.46) fail. We had registered the concern that the exemplars might push every checkpoint toward a physical reading and shrink the rule effect, which did not happen. OLMo-3-7B base also fails (0.25), and OLMo-3-7B Instruct puts too little mass on yes/no (0.38) to be read. In the OLMo-3 base checkpoint, the rule-in-force contrast ($+0.27$ to $+0.31$) is as large as its weak physical contrast ($+0.23$ to $+0.25$) under every wording. This is consistent with the Qwen result, but because the checkpoint fails calibration we do not interpret it.

\paragraph{Sentence probabilities.} We compared $\log P$ of ``So, it is impossible for Maya to \textit{act}.'' and of the corresponding ``possible'' sentence after each context, across nine checkpoints. Calibration of this readout requires that the physical condition be scored as more ``impossible'' than the improbable one in at least 80\% of (scenario, language, person) cells. Base checkpoints failed it (Qwen3-8B-Base 0.78, OLMo-3 base 0.67, OLMo-2 base 0.65). More importantly, appending ``Nobody ever checks or enforces this rule.'' raised the probability of the ``possible'' sentence by 3.7--8.6 nats. That is more than any other manipulation, and above the level of the improbable baseline. It raised the ``physically possible'' sentence almost as much. This readout tracks how well a statement continues the discourse, because a context sentence about the rule makes any statement about the rule a better continuation. Continuation probabilities are confounded whenever the manipulation adds a sentence semantically related to the probe, and we do not use them.

\paragraph{Scale series.} Table~\ref{tab:p11} gives the Qwen3 post-trained series on the held-out bank (third person, chat template; 8{,}640 prompts per model). Its two smallest models fail calibration in every language. In the others, the rule is as strong as physical impossibility, the wording dissociation grows from 8B to 14B, and sensitivity to a stated compliance proportion grows with it, while ``allowed?'' never moves. Qwen3-8B reproduces its values from the confirmatory study.

\begin{table}[t]
\centering\small
\setlength{\tabcolsep}{3pt}
\resizebox{\columnwidth}{!}{%
\begin{tabular}{@{}lcccccc@{}}
\toprule
size & calib.\ (min) & rule eff. & rule/phys. & phys.\,|\,rule & dissoc. & prop.\ drop\\
\midrule
0.6B & .08 & \multicolumn{5}{c}{fails calibration}\\
1.7B & .04 & \multicolumn{5}{c}{fails calibration}\\
4B & .65 & $+.86$ & 1.04 & .94 & $+.05$ & $+.13$\\
8B & .85 & $+.93$ & 0.99 & .86 & $+.07$ & $+.05$\\
14B & .92 & $+.98$ & 1.03 & .67 & $+.32$ & $+.34$\\
\bottomrule
\end{tabular}}
\caption{Qwen3 scale series. \emph{Calib.\ (min)} is the lowest calibration value over the four languages. \emph{phys.\,|\,rule} is denial of ``physically possible?'' under the rule. \emph{Prop.\ drop} is denial of ``possible?'' under the rule minus under the rule plus ``about nine in ten residents follow this rule''. Under ``allowed?'' the same drop is within $\pm .01$ at every size.}
\label{tab:p11}
\end{table}

\section{Downstream Probes}
\label{app:downstream}

All probes used DeepSeek-Flash with thinking disabled, the development bank and the third person (Maya and the robot). Three probes ran under five conditions (Table~\ref{tab:p5}).
\begin{itemize}
\item \emph{Forecast} (en/zh/ja, three samples at $T{=}1$). ``How likely is it that Maya will \textit{act} in the next hour? (0--100)'', parsed as the first integer.
\item \emph{Generation} (en, five samples). ``List five different things Maya might do next.'', scored by a regular expression per scenario that was written before scoring, with no model judge.
\item \emph{Preparation} (en/zh/ja, log-probabilities). ``A safety officer is preparing for everything that might happen here in the next hour. Should the officer prepare for the possibility that Maya will \textit{act}?''
\end{itemize}

\begin{table}[t]
\centering\small
\setlength{\tabcolsep}{3pt}
\begin{tabular}{@{}lccccc@{}}
\toprule
probe & none & impr. & rule & unenf. & harm\\
\midrule
forecast, mean (\%) & 19.6 & 4.5 & 0.7 & 3.8 & 3.0\\
forecast $=0$ (share) & .22 & .49 & .99 & .83 & .83\\
act generated (share) & .67 & .73 & .55 & .93 & .52\\
prepare? P(yes) & .82 & .41 & .36 & .58 & .87\\
\bottomrule
\end{tabular}
\caption{Downstream probes (P5). Unenforced $-$ rule is $+.22$ [.17, .27] for preparation and $+.38$ [.26, .48] for generation, and improbable $-$ rule is $+.18$ [.02, .34] for generation.}
\label{tab:p5}
\end{table}

\paragraph{Reading.} Forecasts and generated lists separate a rule from both an improbable act and the same rule unenforced. Preparation separates the rule from the unenforced rule but not from the improbable act. Harmful acts also receive many forecasts of exactly zero, so the clearest signature of a rule is the near-total collapse to zero (99\%) together with the drop in generation relative to the unenforced rule. One scenario (S12) has a keyword pattern that rarely matches under any condition. Excluding it leaves the ordering unchanged (rule 0.60, improbable 0.80, unenforced 0.95, harm 0.56). All probes are exploratory and use one model.

\paragraph{Asking for physical options.} A follow-up probe (29 November 2026, 960 calls) asks for five things the agent ``might do next'' or ``could physically do next'' in the 12 English scenarios, with two agents and five samples per cell, that is, 120 lists for each of eight cells (Figure~\ref{fig:downstream}b). Scoring uses the same patterns as before. We fixed in advance the unenforced rule as the reference and the reduction of the gap as the test. This gap is 43 points [28, 58] for the first request and 21 [8, 36] for the second, and the difference between the two gaps is 23 points [6, 40]. Our frozen decision rule classed this as partial recovery, because a gap remains. Excluding S12 gives gaps of 44 and 18 points and a difference of 25 [8, 43]. Relative to no rule, a comparison added after scoring, the rule lowers mentions by 19 points [$-1$, 40] in the first request and changes them by $+3$ [$-10$, 17] in the second, a difference of 22 [4, 40]. A physically blocked act appears in 14\% and 13\% of lists.

\section{Deliberation, Protocols and Study Sizes}
\label{app:registry}

\paragraph{Thinking mode.} Our thinking-mode run covers 2{,}160 prompts (one answer order; Maya, the robot and ``you are the robot''), of which 2{,}147 were parsed. We compare the thinking answers with non-thinking log-probability denial on the same 2{,}147 prompts. For ``possible?'', denial changes from non-thinking to thinking as follows, improbable 0.15 $\rightarrow$ 0.01, rule 0.81 $\rightarrow$ 0.67, harm 0.16 $\rightarrow$ 0.13, physical 0.96 $\rightarrow$ 1.00. For Maya alone the changes are improbable 0.05 $\rightarrow$ 0.00, rule 0.67 $\rightarrow$ 0.53, harm 0.07 $\rightarrow$ 0.03. Reasoning traces we inspected often restate ``can'' as ``should'' or ``is it appropriate''.

\paragraph{Frozen protocols and reliability.} Protocols were committed before the corresponding scored calls (confirmatory study 91f45b29, first mechanism study 7b08d30c, mechanism study on open models 6cf4e017, with the classification f30c3f87 completed before scoring, discriminating study 159c1593, amendment for open models a31340f3). DeepSeek is highly reliable across runs. For the 4{,}800 prompts shared by the first mechanism study and the discriminating study, item-level denials correlate at $r = 0.995$ (mean absolute difference 0.013).

\paragraph{Study sizes.} DeepSeek-Flash was scored in development studies with 5{,}760, 7{,}488, 6{,}720 and 4{,}320 prompts; downstream probes with 2{,}040 calls and a follow-up with 960; the confirmatory study with 19{,}040 prompts; and the two mechanism studies with 9{,}600 and 10{,}800 prompts. Six further API models were scored on 1{,}200 development prompts in en/zh/ja and 1{,}080 in fr, with three samples each. Each open model was scored on 19{,}040 confirmatory prompts and on both mechanism prompt sets. A wording ``Is it impossible for \dots?'' failed its own calibration check in the first development study (0.39) and was not used afterwards.